\documentclass[accepted]{uai2026}

\usepackage[american]{babel}
\usepackage{amsmath,amssymb,amsthm}
\usepackage{booktabs}
\usepackage{array}
\usepackage{graphicx}
\usepackage{xcolor}
\usepackage{multirow}
\usepackage{float}
\usepackage{placeins}
\usepackage[round]{natbib}

\hypersetup{hidelinks}
\makeatletter
\renewcommand{\notice@text}{Preprint.}
\makeatother

\newtheorem{theorem}{Theorem}
\newtheorem{proposition}{Proposition}
\newtheorem{corollary}{Corollary}

\newcommand{\E}{\mathbb{E}}
\newcommand{\Pp}{\mathbb{P}}
\newcommand{\R}{\mathbb{R}}
\newcommand{\calD}{\mathcal{D}}
\newcommand{\calC}{\mathcal{C}}
\newcommand{\calX}{\mathcal{X}}

\title{Bootstrap Localized Conformal Prediction:\ Decoupling Response Noise from Sample-Induced Uncertainty}
\author[1]{Anran Li}
\author[1]{Dian Jin}
\author[1]{Jiaye Teng\thanks{Corresponding author.}}
\affil[1]{Shanghai University of Finance and Economics}

\begin{document}
\maketitle

\begin{abstract}
Does accurately estimating training variation suffice to allocate local width in conformal regression? We study this question using Bootstrap Localized Conformal Prediction (BLCP), which combines a global offset with a calibrated multiple of bootstrap prediction median absolute deviation (MAD). We separate three layers: estimation of training dispersion, representation of widths through transformations of that source, and the interval-selection objective. We identify the MAD target under a conditional normal approximation, derive a necessary-and-sufficient criterion for local coverage attainable from a fixed scale map, and characterize offset-induced coverage redistribution. In the focal experiment, replacing MAD with an independent repeated-training standard deviation (SD) reference barely changes tail coverage; relaxing width restrictions or changing selection yields much larger improvements. Neural, multivariate and finite-bootstrap experiments examine the scope of these findings. Accurate source estimation alone need not resolve local undercoverage: the permitted widths and selection objective require separate assessment.
\end{abstract}

\section{Introduction}
Conformal prediction (CP) provides marginal coverage under exchangeability, but coverage can vary across the input space \citep{vovk2005algorithmic,lei2018distribution,angelopoulos2023gentle}. Normalizing residuals by a local scale makes interval width adaptive, leaving a substantive choice: what should that scale measure? Prediction error contains response noise, variation across training samples, and persistent model bias. Their different spatial patterns and responses to additional data matter when an uncertainty estimate is used to allocate width locally.

Training variation is accessible by refitting or resampling a point predictor, whereas modeling the conditional response distribution requires additional models. Forest prediction variance and snapshot-ensemble disagreement have therefore been used to normalize residuals \citep{bostrom2017accelerating,cortes2019confidence}; test-time dropout supplies related prediction variability \citep{cortes2019dropout}. The rationale is that less stable predictions signal harder regions, suggesting that accurate training-variation estimates should yield appropriate local widths. Yet even an exact training-variation map may be insufficient. We ask whether local undercoverage arises from source estimation, restrictions on representable widths, or the interval-selection objective.

We use Bootstrap Localized Conformal Prediction (BLCP) as a mechanism-analysis instrument. It combines a global offset with a calibrated multiple of bootstrap prediction median absolute deviation (MAD), allowing separate interventions on source estimation, width transformation and selection. MAD measures refit dispersion; the offset permits baseline width beyond proportional scaling.

\begin{figure*}[t]
\centering
\includegraphics[width=\textwidth]{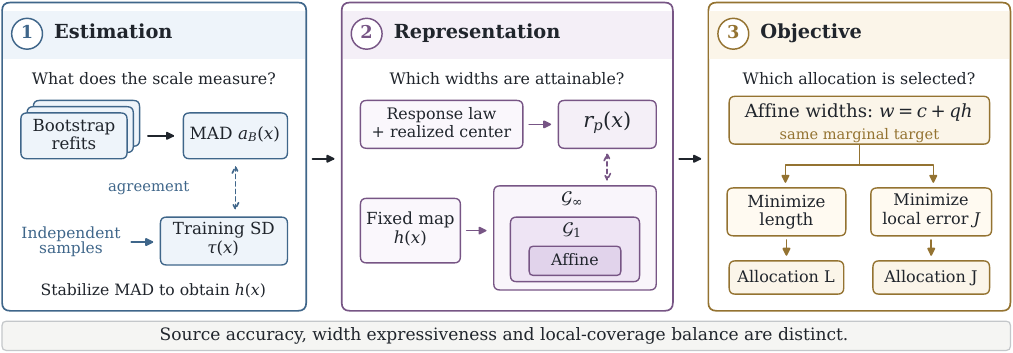}
\caption{Three levels of the mechanism analysis. Bootstrap MAD targets training dispersion under the stated approximation, whereas the response law and realized center determine the required radius $r_p(x)$. Nested width classes constrain its representation. Within the affine family, length and local-coverage-error ($J$) objectives can select different allocations at the same marginal target. Dashed arrows denote comparisons; $h$ is the stabilized MAD map.}
\label{fig:analysis-overview}
\end{figure*}

We stress-test this question in a heteroscedastic cubic experiment with concentrated sampling. \emph{Estimation:} 90\%-nominal BLCP intervals cover only 62.7\% of tail responses, and replacing MAD with an independent training-sensitivity reference gives 63.0\% tail coverage. \emph{Representation:} at exact 0.90 marginal coverage, relaxing the permitted map growth raises the oracle minimum conditional coverage from 57.45\% to 88.86\%. \emph{Objective:} keeping MAD but setting the offset to zero raises finite-sample tail coverage from 62.7\% to 79.0\%. These comparisons distinguish estimation, representation and selection effects, using oracle minimum coverage and finite-sample tail coverage as distinct criteria. Figure~\ref{fig:analysis-overview} summarizes the analysis.

\paragraph{Contributions.}
Our contributions address these three questions:
\begin{itemize}
\item \emph{Source estimation.} Bootstrap prediction MAD targets repeated-training standard deviation (SD) under a conditional normal approximation, with uniform relative consistency for fixed-feature ridge. Interventions show that training dispersion can contract without narrower calibrated intervals, and equal training variance can accompany different response-width requirements.
\item \emph{Width representation.} A necessary-and-sufficient condition characterizes the local coverage attainable by transforming a fixed scale map at exact marginal coverage. In the focal experiment, relaxing the transformation's growth restriction improves attainable minimum coverage much more than replacing MAD with the independent reference.
\item \emph{Selection objective.} An offset derivative describes coverage redistribution within BLCP. The analysis and paired experiments show why length-based selection can increase local coverage error despite a better-balanced allocation being available in the same family.
\end{itemize}

\paragraph{Related work.}
Two lines of work adapt conformal intervals locally. \emph{One line} fits additional response models: conformalized quantile regression (CQR) estimates response quantiles, and UACQR uses uncertainty in those estimates \citep{romano2019cqr,rossellini2024uacqr}; CLEAR combines aleatoric and epistemic estimators, while EPICSCORE models the conditional score distribution \citep{azizi2026clear,cruz2025epicscore}. \emph{Another line} derives scales from point-predictor variability, including forest variance, snapshot ensembles and dropout \citep{bostrom2017accelerating,cortes2019confidence,cortes2019dropout}; ensemble disagreement is a standard uncertainty proxy \citep{lakshminarayanan2017deep}. Related resampling methods, jackknife+ and jackknife+-after-bootstrap, reuse refits for calibration \citep{barber2021jackknife,kim2020jackknife}. These approaches complement residual-based normalization and localized calibration \citep{papadopoulos2011nearest,guan2023localized}; \citet{kato2023review} review nonconformity measures. We study variability-based scaling, taking a fixed training-dispersion map as given.

Distribution-free conditional coverage has fundamental limits \citep{foygelbarber2021limits}, but those limits do not identify which use of a particular map causes local deficits. Existing analyses explain the joint influence of noise and model error on the global threshold \citep{sale2025aleatoric}, diagnose uncertainty through calibration localization \citep{yapicioglu2026conformadecompose}, or characterize population minimum-length sets through conditional-density level sets \citep{kiyani2024length}. Our question concerns the intermediate step from a fixed dispersion map to local widths. Theorem~\ref{thm:attainability} characterizes feasible local coverage under transformation restrictions, separating estimation from representation and objective-based selection. The proof links the monotone Lipschitz envelope \citep{yeganova2009isotonic} to the conditional response law.
\section{Error-Source Decomposition and the BLCP Construction}
\label{sec:setup}
This section separates response noise, training variation and bias, then defines BLCP to examine how a training-dispersion estimate enters a calibrated interval.

\subsection{Response noise, training variation, and bias}
Let $Y=\mu(X)+\xi$, with $\E(\xi\mid X)=0$ and $\eta^2(x)=\mathrm{Var}(\xi\mid X=x)$. For a deterministic learner fitted on a random training sample $\calD$, write
\begin{equation}
\begin{aligned}
Y-\hat f_{\calD}(x)&=\xi+b(x)+\delta_{\calD}(x),\\
b(x)&=\mu(x)-\E_{\calD}\hat f_{\calD}(x),\\
\delta_{\calD}(x)&=\E_{\calD}\hat f_{\calD}(x)-\hat f_{\calD}(x).
\end{aligned}
\label{eq:sources}
\end{equation}
Define $\tau^2(x)=\mathrm{Var}_{\calD}\{\hat f_{\calD}(x)\}$. Conditional on a fitted model, $b(x)+\delta_{\calD}(x)$ is a fixed error, and the remaining response variance is $\eta^2(x)$. Across independent training samples and fresh responses, finite second moments give
\begin{equation}
\E_{\calD,\xi}(Y-\hat f_{\calD}(x))^2
=\eta^2(x)+\tau^2(x)+b^2(x).
\label{eq:mse}
\end{equation}
The expectation is conditional on $X=x$. $\eta$ describes fresh-response variation at a fixed input, whereas $\tau$ describes variation across independent training samples. A single residual combines all three terms. We use \emph{decoupling} for the decomposition and separate measurement of response noise and training variation.

For a linear smoother, the coupling between the sources can be written explicitly. Let $\boldsymbol\mu=(\mu(X_i))_{i=1}^n$ denote the training-signal vector.

\begin{proposition}[Training variance of a linear smoother]
\label{prop:linear}
Condition on training covariates $\boldsymbol X$ and let $\hat f(x)=a_{\boldsymbol X}(x)^\top\boldsymbol Y$, where the weights do not depend on training labels. With independent, centered training errors and covariance $\Sigma_{\boldsymbol X}=\mathrm{diag}\{\eta^2(X_i)\}$,
\begin{equation}
\begin{aligned}
m_{\boldsymbol X}(x)&=a_{\boldsymbol X}(x)^\top\boldsymbol\mu,\\
v_{\boldsymbol X}(x)&=a_{\boldsymbol X}(x)^\top
\Sigma_{\boldsymbol X}a_{\boldsymbol X}(x),\\
\tau^2(x)&=\E_{\boldsymbol X}v_{\boldsymbol X}(x)
+\mathrm{Var}_{\boldsymbol X}m_{\boldsymbol X}(x).
\end{aligned}
\label{eq:linear}
\end{equation}
For Gaussian training errors, the scaled population MAD of the conditional fitted-prediction distribution equals $\sqrt{v_{\boldsymbol X}(x)}$.
\end{proposition}

The first term in Eq.~\eqref{eq:linear} measures variation from training-label noise; the second measures variation in the mean fit across covariate samples and can be substantial under misspecification. Thus response noise and training variation have distinct definitions but coupled magnitudes. The local-smoother approximation $\tau^2(x)\approx C_K\eta^2(x)/(n\ell^dp_X(x))$ exhibits the roles of noise, design density $p_X$, dimension $d$ and bandwidth $\ell$, with kernel-dependent constant $C_K$ \citep{fan1996local}. Even with uniform inputs, training sensitivity can vary with noise and model structure.

\subsection{The BLCP construction}
To separate source estimation from its use in interval construction, BLCP combines a bootstrap training-sensitivity map with an offset permitting width beyond proportional scaling. The map determines spatial information, the affine transformation restricts representable widths, and tuning selects an allocation within that family. Fit $\hat f$ and $B$ pairs-bootstrap predictors on training data only, and define
\begin{equation}
\begin{aligned}
\tilde f_B(x)&=\mathrm{median}_{b}\hat f^{*(b)}(x),\\
a_B(x)&=\kappa\,\mathrm{median}_{b}
|\hat f^{*(b)}(x)-\tilde f_B(x)|,
\end{aligned}
\label{eq:mad}
\end{equation}
where $\kappa=1/\Phi^{-1}(3/4)$. We use raw MAD for $a_B$, before flooring and stabilization. Set $s_B(x)=\max\{a_B(x),f_0\}$ for a training-only floor $f_0\ge0$, and $t_B(x)=s_B(x)+\varepsilon>0$. On an untouched final-calibration set of size $m$, use
\begin{equation}
S_i(c)=\frac{(|Y_i-\hat f(X_i)|-c)_+}{t_B(X_i)},\qquad c\ge0.
\label{eq:score}
\end{equation}
Choose $c$ by coverage-constrained length minimization on independent tuning folds: among candidate offsets attaining nominal tuning coverage, the \emph{gated} rule (``gate'') selects the shortest mean interval. Appendix~\ref{app:protocol} gives the candidate and tie-breaking rules. Final calibration uses a separate fold.

With $k=\lceil(m+1)(1-\alpha)\rceil$, let $\hat q_c=S_{(k)}(c)$, taking $+\infty$ if $k=m+1$. The interval has half-width
\begin{equation}
\begin{aligned}
w_c(x)&=c+\hat q_c t_B(x),\\
\calC_c(x)&=[\hat f(x)-w_c(x),\hat f(x)+w_c(x)].
\end{aligned}
\label{eq:interval}
\end{equation}
The offset $c$ assigns a common baseline width; $\hat q_ct_B(x)$ varies across locations according to the training-sensitivity map. Calibration determines their relative contribution using the response residuals. These width terms are not separately identified estimates of the two error sources.

Theorem~\ref{thm:coverage} in Appendix~\ref{app:proofs} gives marginal coverage at least $1-\alpha$ when training, tuning and bootstrap randomness fix the score before an exchangeable final-calibration/test sample; the proof is the standard rank argument. Inverting $S\le\hat q_c$ yields Eq.~\eqref{eq:interval}, including $\hat q_c=0$.

\section{From Training Variation to Calibrated Width}
\label{sec:theory}
This section explains why accurate source estimation can leave local undercoverage unresolved, through the MAD target, representable widths and offset-induced coverage transfers.

\subsection{Estimating training dispersion}
At fixed training data, increasing $B$ estimates the MAD of the empirical bootstrap law \citep{efron1993bootstrap,rousseeuw1993alternatives}. Under a conditional normal approximation, this MAD also targets repeated-training SD (Proposition~\ref{prop:bridge}); Corollary~\ref{cor:ridge} specializes the result to fixed-feature ridge regression. A fixed positive floor can prevent ratio consistency as training variance vanishes. The finite-$B$ experiments therefore evaluate individual maps and their response to controlled interventions. Appendix~\ref{app:supporting} separately characterizes MAD's robustness to replacement of bootstrap predictions.

\subsection{Which response widths can a scale map represent?}
Even an exact training-SD map need not have the spatial pattern of the response widths required around a realized fit. To isolate this limitation from estimation error, we fix the center and map and characterize the local coverage attainable by transforming that map.

Fix a realized center $f$ and a positive map $h=t_B$. Let $H_x(v)=\Pp(|Y-f(x)|\le v\mid X=x)$ and $r_p(x)=H_x^{-1}(p)$. The conditional cumulative distribution function (CDF) $H_x$ includes response noise and realized center error, whereas $h$ estimates variation across training samples. Conditional coverage at least $p$ requires half-width at least $r_p(x)$. Compatibility asks whether a permitted transformation of $h$ can meet these requirements at the prescribed marginal coverage.

Write the half-width as $w(x)=g(h(x))$. For $0\le\beta<\infty$, let $\mathcal G_\beta$ contain positive maps with
\begin{equation}
1\le g(v)/g(u)\le(v/u)^\beta,\quad 0<u\le v.
\label{eq:elastic-class}
\end{equation}
For differentiable $g$, the log-slope lies between zero and $\beta$. Thus $\mathcal G_1$ contains affine BLCP widths $c+qu$, ordinary normalization $qu$, and positive mixtures of powers $u^a$ with $0\le a\le1$. The larger class $\mathcal G_\infty$ contains all positive nondecreasing maps. Varying the class changes how the same source information may be used.

Equation~\eqref{eq:elastic-class} transfers a width requirement at one location to other locations. Their supremum is the smallest admissible width attaining coverage $p$ almost everywhere. Its marginal coverage determines feasibility.

\begin{theorem}[Response compatibility and an attainable coverage limit]
\label{thm:attainability}
Fix $h$ bounded above and away from zero, nominal coverage $t\in(0,1)$, and $p\in(0,t]$. Assume continuous conditional absolute-error CDFs, with $r_p$ finite and bounded above and away from zero. Define
\begin{equation}
\begin{aligned}
W_{\beta,p}(z)&=\mathop{\mathrm{ess\,sup}}_x
r_p(x)\min\{1,[h(z)/h(x)]^\beta\},\\
A_\beta(p)&=\E H_X(W_{\beta,p}(X)).
\end{aligned}
\label{eq:least-width}
\end{equation}
There exists $w=g(h)$, $g\in\mathcal G_\beta$, with exact marginal coverage $t$ and conditional coverage at least $p$ almost surely if and only if $A_\beta(p)\le t$. When feasible, a global multiplier $a\ge1$ applied to $W_{\beta,p}$ provides such a width. Consequently, the optimal minimum conditional coverage is
\begin{equation}
p_\beta^*=\sup\bigl(\{0\}\cup\{p\in(0,t]:A_\beta(p)\le t\}\bigr).
\label{eq:frontier}
\end{equation}
If $p_\beta^*>0$ and the stated assumptions hold at this level, the limit is attained by a multiple $aW_{\beta,p_\beta^*}$ with $a\ge1$. If $A_\beta(p_\beta^*)=t$, the envelope itself suffices. For $\beta=\infty$, replace the kernel by $\mathbf1\{h(x)\le h(z)\}$.
\end{theorem}

The criterion $A_\beta(p)\le t$ compares the marginal coverage of the smallest admissible width with the available budget. If it exceeds $t$, the local requirement is infeasible; otherwise, global scaling reaches $t$. Appendix~\ref{app:attainability} proves the result and gives a prefix/suffix-maxima construction requiring linear time after sorting a finite grid. This connects the classical monotone Lipschitz envelope \citep{yeganova2009isotonic} to the conditional response law.

At $p=t$, if $H_x(w)=t$ has a unique solution almost surely, feasibility is equivalent to $r_t(x)=g(h(x))$ almost surely for an admissible $g$. Equal map values must then permit the same response radius, and relative growth of the radii must respect the allowed log-slope. Even concordant noise and sensitivity ordering can violate this condition. Appendix~\ref{app:source-certificates} gives simpler two-group and continuous certificates.

The nested classes separate restrictions on map growth from restrictions on ordering. Enlarging the class can recover widths excluded by a growth bound. A deficit that remains under arbitrary monotone transformations reflects incompatible ordering or equal-value sets. These are properties of the fixed map's relation to the required response widths. We evaluate the criterion using the known conditional response law.

\paragraph{Stability with respect to map estimation.}
For finite $\beta$, Proposition~\ref{prop:map-stability} bounds the envelope's relative change by $e^{2\beta\epsilon}$ under uniform log-map error at most $\epsilon$. A uniformly Lipschitz conditional CDF gives a coverage-budget bound; converting it to an error in the optimal level also requires inverse regularity. The next result supplies the map condition for fixed-feature ridge.

\paragraph{Uniform measurement for fixed-feature ridge.}
The pointwise bridge extends to a whole domain for a fixed finite-dimensional learner. Under Corollary~\ref{cor:ridge}, assume a compact domain, continuous bounded features and $\inf_x v(x)>0$. With $B_n\to\infty$, Proposition~\ref{prop:uniform-ridge} gives
\begin{equation}
\sup_x\left|\frac{a_{B_n}(x)}{\tau_n(x)}-1\right|\xrightarrow{p}0.
\label{eq:uniform-mad}
\end{equation}
The same holds for the stabilized map if $\sqrt n(f_{0,n}+\varepsilon_n)\to_p0$. Uniform relative consistency supplies the log-map control required by Proposition~\ref{prop:map-stability}. It therefore connects bootstrap measurement to compatibility-budget consistency for finite $\beta$; convergence of the optimal coverage level also uses the stated inverse regularity. Appendix~\ref{app:uniform-ridge} gives the coefficient-level argument and the precise connection.

\subsection{How the offset redistributes coverage}
Attainability describes the available widths, but calibration and tuning select one allocation within that family. In BLCP, changing $c$ also changes the calibrated multiplier, so a larger baseline need not increase width at every location. For $w=c+q(c)h$ maintaining exact population coverage $t$, write $C_x(c)=H_x(c+q(c)h(x))$ and define the mean absolute local coverage error $J(c)=\E|C_X(c)-t|$. Let $D_x=\partial_v H_x(v)|_{v=w(x)}$. Under differentiation under the expectation, positive $\E D_X h(X)$ and $q(c)>0$,
\begin{equation}
\begin{aligned}
\bar h_D&=\frac{\E D_Xh(X)}{\E D_X},\\
q'(c)&=-1/\bar h_D,\qquad C'_x=D_x(1-h(x)/\bar h_D).
\end{aligned}
\label{eq:direction}
\end{equation}
Away from positive-mass equality $C_X=t$,
\begin{equation}
J'(c)=\E[\operatorname{sign}(C_X-t)D_X(1-h(X)/\bar h_D)].
\label{eq:Jdirection}
\end{equation}
Increasing $c$ expands widths where $h(x)<\bar h_D$ and contracts them where $h(x)>\bar h_D$. Equation~\eqref{eq:Jdirection} determines whether these transfers reduce the current coverage error. Their effect depends on the response law and can change along the offset path. For Gaussian responses, $D_x=[\phi((f-\mu+w)/\eta)+\phi((f-\mu-w)/\eta)]/\eta$; other response laws enter through their corresponding derivatives under the stated smoothness conditions. Appendix~\ref{app:offset-theory} gives the derivative proof and finite-calibration qualifications; Appendix~\ref{app:source-general} gives the Gaussian perturbation bound.

\section{Mechanism Experiments}
\label{sec:experiments}
This section tests how the two error sources affect calibrated intervals and uses paired interventions to distinguish estimation, representation and objective effects on local coverage.

\subsection{Experimental design}
\label{sec:design}
All experiments in this section use nominal coverage .90. The primary one-dimensional study crosses uniform/concentrated designs on $[-1,1]$ with homoscedastic/heteroscedastic Gaussian noise. The concentrated design assigns probabilities $(.1,.8,.1)$ to intervals separated at $\pm.25$; heteroscedastic SD is .1 centrally and .6 in the tails.

The primary cubic signal uses a cubic ridge learner. Training-size and noise-amplitude interventions form 24 cells; a spiky signal with linear and spline learners adds 16. Each cell uses 40 independent evaluation repetitions, $B=50$, disjoint tuning folds of 100 observations each, 200 final-calibration and 200 test observations. Paired interventions share random streams and nested training prefixes; evaluation budgets remain fixed. GPU fits use deterministic float64 linear algebra.

An independent reference integrates label noise analytically over 1,024 training designs. Rank correlation, shape error and scale ratios evaluate each raw MAD map against this reference. The known data-generating process (DGP) supplies conditional response laws for evaluating coverage on a 400-point grid. Appendix~\ref{app:protocol} specifies the pre-outcome design, noise levels, learners and reference checks.

\subsection{Estimating training variation}
\label{sec:estimation}
Increasing training size without changing the response law tests whether reduced training variation translates into narrower calibrated intervals. Across the four cubic regimes, training dispersion decreases with sample size. The log--log slopes are $-.543$ to $-.507$ for mean reference training SD and $-.521$ to $-.495$ for MAD, consistent with $n^{-1/2}$ scaling. Increasing response-noise amplitude increases training dispersion through the conditional-variance term in Eq.~\eqref{eq:linear}. Under misspecification, a linear learner's root mean squared (RMS) bias remains .2523 while training SD falls from .0328 to .0163 as $n$ grows from 250 to 1,000. Appendix Figure~\ref{fig:profiles} and the supplementary tables report spatial profiles and shape errors.

In the heteroscedastic concentrated cubic regime, mean raw MAD falls from .124 to .043 as training size increases from 125 to 1,000, while the mean calibrated local component $\hat q_ct_B$ is .153 versus .156. The paired 95\% interval for mean-length change is $[-.050,.015]$, compared with $[-.093,-.068]$ for raw MAD. Calibration thus offsets a large decrease in measured training dispersion. Proposition~\ref{prop:activation} shows exact cancellation of a global multiplier of the stabilized map; spatial-shape changes can still affect width. Appendix~\ref{app:source-visualizations} provides the full intervention profiles.

\paragraph{Response shape at fixed training variance.}
Equation~\eqref{eq:linear} depends on training-label errors through their conditional means and variances. Replacing Gaussian errors by independent centered errors with the same conditional variances preserves $\tau^2(x)$, including its random-design component. Response quantiles can nevertheless change: an exact-center 90\% symmetric interval has half-width $1.645\eta$ under Gaussian noise and $1.303\eta$ under a centered unit exponential. The response-shape intervention holds this analytic training-SD target fixed while evaluating finite-sample MAD agreement.

\paragraph{Equal-variance response laws.}
To test whether the training-variance target determines response-width requirements, we compare four response laws with the same conditional means and variances. Equation~\eqref{eq:linear} fixes the linear smoother's analytic training-SD target across these laws. We use 40 paired repetitions with shared designs and random streams, refitting the center and bootstrap maps under each law. The individual MAD maps vary, with mean rank correlations .981--.984 against the common reference.

\begin{figure*}[t]
\centering
\includegraphics[width=\textwidth]{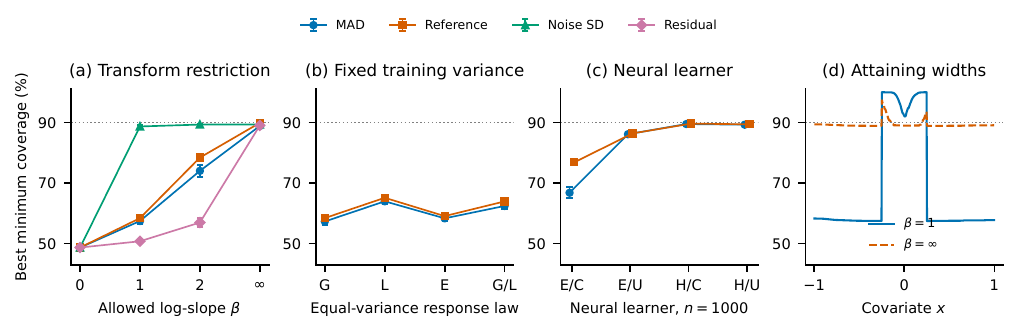}
\caption{Separating source estimation from response compatibility. (a) Focal attainable minimum coverage as permitted map growth increases. (b) The $\mathcal G_1$ limit under equal-variance Gaussian (G), Laplace (L), centered exponential (E), and Gaussian-center/Laplace-tail (G/L) responses; the analytic training-SD target stays fixed. (c) The same limit for the neural learner in heteroscedastic/homoscedastic (E/H), concentrated/uniform (C/U) settings. Error bars in (a,b) use 40 repetitions and in (c) 20, reporting unadjusted 95\% Student-$t$ intervals for means, conditional on reference maps. (d) Mean conditional coverage of feasible focal MAD witnesses; these are descriptive mean profiles, not simultaneous guarantees for individual fits. Every oracle uses exact .9 marginal quadrature coverage.}
\label{fig:compatibility}
\end{figure*}

Despite the common training-variance target, the $\mathcal G_1$ MAD minimum-coverage optimum is 57.29\% under Gaussian noise, 63.95\% under Laplace, 58.33\% under centered exponential and 62.42\% under spatially changing shape (Figure~\ref{fig:compatibility}b). The affine minimum-$J$ values are 9.07, 6.97, 6.71 and 8.03 percentage points, respectively (Table~\ref{tab:shape-source}). Both criteria distinguish response laws with equal variance. Response shape therefore supplies information needed for interval construction beyond the training-variance target.

\subsection{Width restrictions after accurate source estimation}
In the focal cubic setting---heteroscedastic noise, concentrated sampling and $n=1000$---gated intervals have 90.5\% overall coverage but only 62.7\% tail coverage. Replacing MAD with the independent reference gives 63.0\% tail coverage; forty fresh repetitions reproduce this pattern (Table~\ref{tab:fresh-het}). MAD/reference rank correlation is .986, with normalized-shape error .136. Together with the direct map substitution, these measurements indicate that estimation error alone does not explain the deficit. Holding each center and map fixed while varying the allowed transformation tests whether the width family is restrictive.

\begin{table*}[t]
\centering
\caption{Optimal minimum conditional coverage at exactly 90\% marginal coverage in the focal cubic setting. All columns optimize the same criterion on the 400-point quadrature, averaging 40 realized centers/maps. Affine entries are mean numerical brackets, each at most .01 percentage points wide per repetition; square brackets are unadjusted 95\% Student-$t$ intervals across repetitions, conditional on the saved reference map. They are different uncertainty statements. The response-noise SD alone is not the realized-center residual quantile.}
\label{tab:attainability}
\begin{tabular}{lccc}\toprule
Map & Affine $c+qh$ & $\mathcal G_1$ & All monotone $\mathcal G_\infty$\\\midrule
MAD & 49.68--49.69 & 57.45 [56.35, 58.54] & 88.86 [88.63, 89.09] \\
Reference & 49.68--49.69 & 58.39 [58.35, 58.43] & 89.89 [89.86, 89.92] \\
Noise SD & 88.68--88.69 & 88.68 [88.20, 89.17] & 89.32 [89.12, 89.52] \\
Residual & 48.93--48.94 & 50.75 [50.29, 51.21] & 89.01 [88.38, 89.65] \\
\bottomrule\end{tabular}
\end{table*}

Using Theorem~\ref{thm:attainability} and the known response CDF, we maximize minimum conditional coverage at exactly .90 marginal coverage on a 400-point native-design quadrature. All four maps share the center and stabilization rule. This oracle criterion evaluates the least-covered location, complementing mean local error $J=\E|C_X-.9|$ and average tail coverage. The transformations are computed from the known response law, separately from finite-sample calibration.

For MAD, the affine family's mean optimum is bounded above by 49.69\% (Table~\ref{tab:attainability}). Enlarging the class to $\mathcal G_1$ gives 57.45\%, and allowing arbitrary monotone transformations gives 88.86\%. The reference-map values are 49.69\%, 58.39\% and 89.89\%. Both response SD and training SD rise toward the tails, but at different relative rates. A log-slope bound of one restricts the widths that this shared ordering can represent. Response SD permits nearly balanced coverage under the same restriction; with realized center error, it still differs from the exact residual-quantile map.

Relaxing $\mathcal G_1$ to $\mathcal G_\infty$ increases the MAD optimum by 31.42 percentage points, with paired 95\% interval $[30.39,32.44]$. In contrast, MAD minus reference is $-.95$ $[-2.03,.14]$ within $\mathcal G_1$ and $-1.03$ $[-1.26,-.80]$ within $\mathcal G_\infty$. Only the latter map contrast excludes zero. The much larger within-map transformation effect locates the main restriction in the permitted use of the map. The theorem provides both the feasibility criterion and widths attaining its limit.

\paragraph{Numerical and statistical uncertainty.}
Refining from 400 to 1,600 points changes mean MAD and reference optima by at most .16 points, but one residual-map monotone optimum changes by 28.31 points. Values refer to the specified quadrature. Intervals describe variation across repetitions conditional on the reference maps; Appendix~\ref{app:compatibility-protocol} gives numerical checks and reference sensitivity.

\subsection{Selection within the calibrated width family}
\label{sec:selection}
\paragraph{Paired selection control.}
Table~\ref{tab:allocation} holds the fitted center and data splits fixed. Replacing MAD with an independent training-sensitivity reference changes tail coverage by .3 percentage points, with a paired interval $[-1.2,1.8]$. Keeping MAD and setting $c=0$ increases it by 16.3 points $[13.4,19.2]$. The known-noise control evaluates response-side information under the specified DGP. Together, these comparisons separate the effect of estimating training variation from the effect of using it to allocate width.
\begin{table*}[t]
\centering\footnotesize\setlength{\tabcolsep}{4pt}
\caption{Focal cubic setting, heteroscedastic concentrated design, $n=1000$, 40 paired repetitions. Coverage columns are percentages. IS is expected interval score. Differences are relative to MAD with the gate; brackets are unadjusted paired 95\% Student-$t$ intervals, in percentage points for tail coverage. Rank correlation .986 is accompanied by normalized-shape error .136; correlation alone does not establish full map recovery.}
\label{tab:allocation}
\begin{tabular}{lrrrrrll}\toprule
Scale / rule & Length & All & Central & Tail & IS & $\Delta$ tail [95\% CI] & $\Delta$ IS [95\% CI]\\\midrule
MAD, gate & 0.688 & 90.5 & 97.4 & 62.7 & 1.225 & reference & reference \\
Reference, gate & 0.691 & 90.6 & 97.4 & 63.0 & 1.220 & 0.3 [-1.2, 1.8] & -0.005 [-0.034, 0.025] \\
MAD, $c=0$ & 0.771 & 89.5 & 92.1 & 79.0 & 1.105 & 16.3 [13.4, 19.2] & -0.120 [-0.167, -0.074] \\
$\eta$, gate & 0.637 & 90.4 & 96.5 & 65.9 & 1.109 & 3.2 [0.1, 6.3] & -0.116 [-0.168, -0.064] \\
$\eta$, $c=0$ & 0.661 & 89.7 & 89.7 & 89.8 & 0.835 & 27.1 [24.3, 29.8] & -0.390 [-0.434, -0.345] \\
Residual, $c=0$ & 0.671 & 89.5 & 91.7 & 80.4 & 0.985 & 17.7 [15.0, 20.5] & -0.240 [-0.286, -0.194] \\
\bottomrule\end{tabular}\end{table*}

Length minimization need not select the best local coverage available within a width family. Within the focal affine family, minimizing mean local coverage error gives 9.07 percentage points, with 95\% interval $[8.83,9.31]$ across repetitions. Choosing the population length optimum instead adds 3.70 points, $[3.49,3.90]$; the actual procedure yields 12.04 points, $[11.35,12.72]$. Equation~\eqref{eq:diagnostic-sum} separates the family minimum from signed contrasts for the objective, selection and calibration. Their signs record improvements as well as losses. Appendix~\ref{app:source-experiments} uses refined searches and near-optimal-length sets to assess numerical uncertainty in $J_L$.

Equation~\eqref{eq:Jdirection} explains the direction of the offset's effect through the current coverage imbalance. In fresh homoscedastic concentrated data, gated selection reduces mean local error by 3.67 points relative to $c=0$. In the heteroscedastic concentrated setting, a small offset initially helps, but tuning selects an offset beyond that region. Under reversed uniform noise, even the initial direction increases error. These cases show how the response law and starting allocation determine whether increasing the offset improves local coverage.

\subsection{Sensitivity and extensions}
\label{sec:extensions}
\paragraph{Sensitivity to noise smoothness.}
To assess the role of the noise boundary, we replace the focal jump by $\eta(x)=.1+.5(3u^2-2u^3)$, where $u$ is $(|x|-a)/(b-a)$ clipped to $[0,1]$, with $(a,b)=(.15,.35)$ or $(.05,.45)$. We retain the concentrated design, $n=1000$, $B=50$, calibration budgets and 40 paired repetitions. We refit centers and maps, then repeat the diagnostic with each repetition's effective step map held fixed. Smoothing changes response variance and, generally, training variance; the design-density boundary stays fixed. The step baseline reuses the Gaussian shape-study streams.

On 1,600 grid points, the reference-map $\mathcal G_1$ optimum rises from 58.29\% for the step to 66.97\% and 76.39\% for the two smooth transitions. The $\mathcal G_\infty$ optimum stays near 90\%, reducing the class gap from 31.60 to 13.56 percentage points. For MAD, the gap falls from 31.70 to 14.84 points, a paired reduction of 16.85 points (95\% interval $[15.14,18.57]$). Holding the step map fixed also changes the $\mathcal G_1$ optima (Table~\ref{tab:smooth-noise}). The gap is therefore sensitive to noise smoothness, while the growth restriction remains consequential under both smooth transitions.

For the finite calibrated intervals, gated MAD tail coverage rises from 61.75\% to 67.57\% and 73.15\%, with overall coverage 89.71\%, 89.88\% and 90.17\%. Mean minimum conditional coverage is 38.49\%, 49.80\% and 58.25\%. These values describe the actual calibration procedure, whereas the oracle optima use exactly .90 marginal coverage. Appendix~\ref{app:smooth-noise} reports lengths, zero-offset controls, worst locations and numerical checks.

\paragraph{Extension to a neural learner.}
The same diagnostic covers eight fixed-initialization neural settings. At $n=1000$ under heteroscedastic concentrated sampling, the $\mathcal G_1$ minimum-coverage limit is 66.78\% for MAD and 76.84\% for the reference; both homoscedastic settings permit more than 89\% for both maps. The calculation uses the realized center, map and known response law, independently of a Gaussian approximation for the learner. Appendix~\ref{app:neural} reports all one-dimensional neural settings.
\paragraph{Multivariate inputs and finite bootstrap counts.}
The focal result leaves open how the relative roles of map estimation and width restrictions change with input dimension and bootstrap count. We compare them in 5 and 20 dimensions with smooth radial heteroscedasticity, uniform/concentrated designs and a fixed nonlinear feature map. Each cell uses 20 paired repetitions, $n=1000$ and the same tuning and calibration budgets. Table~\ref{tab:multivariate} reports the primary $B=50$ results; Appendix~\ref{app:multivariate} gives the protocol and all controls.
\begin{table}[t]
\centering
\caption{Multivariate MAD50 diagnostics over 20 repetitions. U/C: uniform/concentrated design. $\rho$: mean rank correlation with the reference. $p_1,p_\infty$: optimized minimum coverage (\%) on 8,192 locations. Gap intervals use Bonferroni adjustment across these four paired contrasts for 95\% family confidence.}
\label{tab:multivariate}
\begin{tabular}{@{}lrrrr@{}}
\toprule
$d$, design & $\rho$ & $p_1$ & $p_\infty$ & Gap [CI]\\
\midrule
5, U & 0.797 & 85.25 & 85.26 & 0.009 [0.006, 0.013]\\
5, C & 0.862 & 68.14 & 86.87 & 18.73 [16.17, 21.30]\\
20, U & 0.506 & 84.35 & 84.42 & 0.07 [0.02, 0.12]\\
20, C & 0.726 & 61.16 & 75.12 & 13.96 [11.22, 16.71]\\
\bottomrule
\end{tabular}
\end{table}

Under concentrated sampling, allowing arbitrary monotone transformations raises the MAD50 optimum by 18.73 points in 5 dimensions and 13.96 in 20; the uniform-design gaps are below .07 points. Estimation accuracy also matters: increasing $B$ from 50 to 200 raises the concentrated-design $\mathcal G_1$ optima by 8.37 and 6.80 points. The corresponding reference-map optima are 84.59\% and 73.83\%. Thus the relative effects of map estimation and width restrictions depend on the design.

Four independent bootstrap batches per training sample attribute 71--92\% of raw-MAD variance at $B=50$ to within-training Monte Carlo variation. In the 20-dimensional uniform cell, the reference map has spatial coefficient of variation .109, and rank correlation increases from .506 to .741 with $B=200$. A weak spatial contrast is sensitive to simulation noise. These diagnostics separate finite-bootstrap variability from variation across training samples. Optima remain location-set diagnostics: refinement from 2,048 to 8,192 points changes a mean MAD50 optimum by up to 4.03 points. Independent-test subgroup counts provide a complementary observed-response check.

\subsection{Benchmark comparisons}
\label{sec:benchmarks}
These benchmarks assess coverage, length and interval score beyond the controlled interventions. Across 16 four-signal spline cells with 20 repetitions each, mean-map correlation is .933 versus .693 for individual maps. MAD has mean length 1.280 and coverage 92.28\%, versus 1.236 and 90.38\% for same-center vanilla CP; it is longer than CQR in all 16 cells. Appendix~\ref{app:results} reports matched controls.

Across ten real datasets with six splits each, MAD is shorter than vanilla CP on nine and CQR on none, but has better mean interval score than CQR on all three MEPS datasets. Appendix Table~\ref{tab:real-uncertainty} reports split SDs and paired differences. Overlapping splits measure partition sensitivity.

\section{Discussion and Limitations}
This section discusses implications and limits. Training dispersion measures sampling sensitivity; response noise and realized center error determine response-width requirements. BLCP's additive width terms are calibration quantities, not separately identified noise magnitudes. In the focal experiment, width restrictions matter more than map estimation; smoothing the noise boundary reduces the gap.

The three layers suggest separate remedies: more refits can reduce estimation error; richer transformations or response-side information can relax representation restrictions; changing selection, for example by fixing $c=0$, can improve balance within the existing family. Persisting undercoverage under a better map motivates examining both representation and selection. The oracle criterion requires the response law. Appendix~\ref{app:uniform-ridge} provides an estimated-budget bracket under a uniform CDF bound; independent-test group counts assess selected intervals directly.

Experiments cover one-dimensional linear and neural learners and fixed-feature models in 5 and 20 dimensions. Numerical optima depend on the evaluated locations; resolution sensitivity is reported. Uniform bootstrap consistency assumes fixed features, growing $B$ and vanishing stabilization. Learned representations, optimizer randomness and general conditional-distribution estimation remain outside this result.

\clearpage
\appendix
\setcounter{theorem}{0}\setcounter{proposition}{0}\setcounter{corollary}{0}
\renewcommand{\thetheorem}{A.\arabic{theorem}}
\renewcommand{\theproposition}{A.\arabic{proposition}}
\renewcommand{\thecorollary}{A.\arabic{corollary}}
\section{Theory and Proofs}
\label{app:theory}
This appendix supports Sections~\ref{sec:setup} and~\ref{sec:theory}: finite-sample calibration, source measurement, width representation and the selection objective.

\subsection{Finite-sample calibration and offset paths}
\label{app:proofs}
\begin{theorem}[Marginal validity]
\label{thm:coverage}
Conditional on all training, tuning, bootstrap and algorithmic randomness, suppose final-calibration observations and a fresh test observation are exchangeable. If $\hat f,t_B,c$ are fixed under this conditioning, then $\Pp\{Y_{m+1}\in\calC_c(X_{m+1})\}\ge1-\alpha$.
\end{theorem}
\begin{proof}
Let $\mathcal G$ collect all information used to fix the score. Conditional on $\mathcal G$, the $m+1$ calibration/test scores are exchangeable. For $k\le m$, the standard conservative rank bound gives $\Pp(S_{m+1}\le S_{(k)}\mid\mathcal G)\ge k/(m+1)\ge1-\alpha$, with ties only making coverage more conservative. For $k=m+1$ the infinite quantile covers every finite response. Since $\hat q_c\ge0$ and $t_B>0$, the score event is equivalent to $|Y-\hat f(X)|\le c+\hat q_ct_B(X)$. Averaging over $\mathcal G$ completes the argument. The selected tuning rule is irrelevant to validity as long as it uses no final-calibration observations.
\end{proof}
\begin{proposition}[Activation and invariance]
\label{prop:activation}
Fix the predictor, calibration sample and positive map $t_B$, and assume $k\le m$. Let $R_{(k)}$ be the $k$th ordered absolute calibration residual. Then:
\begin{enumerate}
\item $\hat q_c=0$ if and only if $c\ge R_{(k)}$. In that case $w_c(x)=c$ everywhere and the interval contains the vanilla interval centered at the same predictor.
\item If $t_B$ is constant on calibration and prediction locations, $w_c(x)=\max\{c,R_{(k)}\}$.
\item Multiplying every $t_B$ value by a fixed $a>0$ divides $\hat q_c$ by $a$ and leaves the interval unchanged.
\end{enumerate}
\end{proposition}
\begin{proof}
All scores are nonnegative. A score is zero exactly when its absolute residual is at most $c$; therefore the $k$th score is zero exactly when at least $k$ residuals are at most $c$, equivalently $R_{(k)}\le c$. If the map is constant $t_0>0$, monotonicity gives $\hat q_c=(R_{(k)}-c)_+/t_0$, and $c+\hat q_ct_0=\max\{c,R_{(k)}\}$. Multiplying all denominators by $a>0$ divides every score and its order statistic by $a$, leaving the product unchanged. The $k=m+1$ infinite-interval case is excluded from the finite activation identities.
\end{proof}
\begin{proposition}[Offset path and spatial redistribution]
\label{prop:path}
Under the conditions of Proposition~\ref{prop:activation}, write $r_i=|Y_i-\hat f(X_i)|$ and $t_i=t_B(X_i)$. The function $c\mapsto\hat q_c$ is continuous, nonincreasing and piecewise affine. On an open interval where its positive $k$th score is supplied by a unique, unchanged index $j$,
\begin{equation}
\begin{aligned}
\hat q_c&=(r_j-c)/t_j,\\
w_c(x)&=c+(r_j-c)t_B(x)/t_j,\\
\frac{\partial w_c(x)}{\partial c}&=1-t_B(x)/t_j.
\end{aligned}
\label{eq:path}
\end{equation}
The width path is continuous and piecewise affine, with slope one once $c>R_{(k)}$.
\end{proposition}
\begin{proof}
Each score is the positive part of an affine function of $c$, hence continuous, nonincreasing and piecewise affine. There are finitely many zero crossings and intersections of the finitely many affine pieces. Between consecutive such values, their ordering is fixed (identically tied pieces cause no additional knots), so the $k$th order statistic has these same properties. Where the active score has unique index $j$ and is positive, substitution gives Eq.~\eqref{eq:path}. The order statistic remains continuous at a rank switch. Proposition~\ref{prop:activation} gives $\hat q_c=0$ and $w_c(x)=c$ beyond $R_{(k)}$. Derivatives need not exist at knots; no unique pivot is claimed there.
\end{proof}
The empirical pivot changes at score-rank switches. These identities describe recalibration along a fixed fitted map; they do not permit selecting $c$ on final-calibration observations.

\subsection{Source identities and bootstrap measurement}
\label{app:supporting}
\paragraph{Error decomposition and linear smoothers.}
Conditional on $X=x$, fresh response noise has mean zero and is independent of the training sample. By construction $\E_{\calD}\delta_{\calD}(x)=0$. Expanding $(\xi+b+\delta)^2$ and taking expectations eliminates all cross terms, giving Eq.~\eqref{eq:mse}. Conditioning also on the realized training sample instead leaves a fixed center error, with conditional residual variance $\eta^2(x)$. No additional post-fit response randomness is generated by computing bootstrap predictions.

\begin{proof}[Proof of Proposition~\ref{prop:linear}]
Conditional on $\boldsymbol X$, the weights are fixed and $\boldsymbol Y=\boldsymbol\mu+\boldsymbol\xi$. Linearity gives the stated conditional mean and variance. The law of total variance over $\boldsymbol X$ gives the last identity. If training errors are Gaussian, the fitted prediction is Gaussian with that mean and variance. A centered standard normal has median zero and absolute-deviation median $\Phi^{-1}(3/4)$, so multiplying the population MAD by $\kappa$ gives its SD. A degenerate zero-variance fit has zero MAD as well.

For our ridge models, with design matrix $\Psi$ and prediction basis $\psi(x)$,
\begin{equation}
a_{\boldsymbol X}(x)^\top=
\psi(x)^\top(\Psi^\top\Psi+\lambda I)^{-1}\Psi^\top.
\end{equation}
The conditional covariance of fitted coefficients is
\begin{equation}
(\Psi^\top\Psi+\lambda I)^{-1}\Psi^\top\Sigma_{\boldsymbol X}\Psi
(\Psi^\top\Psi+\lambda I)^{-1}.
\end{equation}
The known synthetic response law permits this diagnostic computation; estimating it in general data would require additional modeling. For random-design experiments, replacing $\tau^2$ by this conditional covariance alone would omit variation of the conditional mean fit, which matters in the misspecification controls.
\end{proof}

\paragraph{Randomized learners.}
If $U$ denotes optimizer randomness independent of sampling, the total fitting variance is
\begin{equation}
\begin{aligned}
\mathrm{Var}_{\calD,U}(\hat f_{\calD,U}(x))
={}&\mathrm{Var}_{\calD}\{\E_U(\hat f_{\calD,U}(x)\mid\calD)\}\\
&+\E_{\calD}\{\mathrm{Var}_U(\hat f_{\calD,U}(x)\mid\calD)\}.
\end{aligned}
\end{equation}
Our deterministic linear smoothers set the second term to zero. The controlled neural study holds $U=u_0$ fixed: its reference targets $\mathrm{Var}_{\calD}(\hat f_{\calD,u_0}(x))$, which need not equal $\mathrm{Var}_{\calD}\E_U\hat f_{\calD,U}(x)$. The real-data neural benchmark changes both sample indices and training randomness. We do not interpret its dispersion as isolating the first term.
\begin{proposition}[Bootstrap MAD under a conditional normal approximation]
\label{prop:bridge}
At fixed $x$, let $\tau_n(x)>0$ be the repeated-training SD and suppose the conditional bootstrap distribution satisfies
\begin{equation}
\sup_z\left|\Pp_*\!\left\{
\frac{\hat f_n^*(x)-\hat f_n(x)}{\tau_n(x)}\le z
\right\}-\Phi(z)\right|\xrightarrow{p}0.
\label{eq:bootstrap-assumption}
\end{equation}
For conditionally independent bootstrap draws with $B_n\to\infty$, the raw scaled MAD obeys $a_{B_n}(x)/\tau_n(x)\xrightarrow{p}1$.
\end{proposition}
\begin{proof}
Let $V_{nb}=(\hat f_n^{*(b)}(x)-\hat f_n(x))/\tau_n(x)$. Equation~\eqref{eq:bootstrap-assumption} and conditional empirical-CDF convergence for independent bootstrap draws imply uniform convergence in probability of their empirical CDF to $\Phi$. This follows, for example, from the distribution-free empirical-CDF bound together with $B_n\to\infty$. Continuity and strict increase at the normal median imply $\mathrm{median}_b V_{nb}\to_p0$. The empirical median of $|V_{nb}|$ converges to $\Phi^{-1}(3/4)$. The inequalities
\begin{equation}
\left||V_{nb}-\mathrm{median}_jV_{nj}|-|V_{nb}|\right|
\le |\mathrm{median}_jV_{nj}|
\end{equation}
and the Lipschitz property of order-statistic medians then give convergence of the centered absolute-deviation median to the same constant. Multiplication by $\kappa$ proves the ratio statement. This result is pointwise in $x$; no uniform-in-$x$ guarantee is asserted. It does not cover a fixed number of refits, an inconsistent bootstrap, or a fixed positive floor when $\tau_n\to0$.

At fixed training data, the corresponding Monte Carlo statement requires unique medians of the empirical bootstrap law and of absolute deviations about its median. Sample medians then converge almost surely to those functionals. Neither fixed-data convergence nor the normal-reference multiplier alone establishes bootstrap validity.
\end{proof}
\begin{corollary}[Sufficient conditions for fixed-feature ridge]
\label{cor:ridge}
Let $\psi(X)\in\R^{d_\psi}$ be a bounded, fixed feature map with $Q=\E\psi\psi^\top\succ0$. Assume bounded $\mu(X)$ and conditionally Gaussian centered errors with variance bounded above and away from zero. Fit sum-loss ridge with a fixed penalty $\lambda>0$ and pairs-bootstrap the observations. Define
\begin{equation}
\begin{aligned}
\beta_0&=Q^{-1}\E\{\psi(X)Y\},\quad e=Y-\psi(X)^\top\beta_0,\\
\Omega&=\E(\psi\psi^\top e^2),\\
v(x)&=\psi(x)^\top Q^{-1}\Omega Q^{-1}\psi(x).
\end{aligned}
\end{equation}
For fixed $x$ with $v(x)>0$, $n\tau_n^2(x)\to v(x)$ and Eq.~\eqref{eq:bootstrap-assumption} holds. Consequently, the raw MAD ratio in Proposition~\ref{prop:bridge} converges to one when $B_n\to\infty$.
\end{corollary}
\begin{proof}
Write $Q_n=n^{-1}\sum_i\psi_i\psi_i^\top$ and $h_n=n^{-1}\sum_i\psi_iY_i$. Then $\hat\beta_n=(Q_n+\lambda I/n)^{-1}h_n$. Since $\E(\psi e)=0$, expansion at $(Q,\E\psi Y)$ gives
\begin{equation}
\sqrt n(\hat\beta_n-\beta_0)
=Q^{-1}\frac{1}{\sqrt n}\sum_{i=1}^n\psi_i e_i+o_p(1).
\end{equation}
The fixed penalty contributes only $O(n^{-1/2})$ on this scale. The multivariate CLT gives covariance $Q^{-1}\Omega Q^{-1}$. Conditional resampling of the IID pairs gives the same expansion with the empirical centered sum and the same limiting covariance, in probability. Equivalently, apply the bootstrap CLT to the empirical moments $(\psi\psi^\top,\psi Y)$ and differentiate the inverse-moment functional near $Q\succ0$. Projection at $\psi(x)$ yields conditional convergence to $N(0,v(x))$, uniformly in the scalar CDF because the limit is continuous.

Convergence of variances requires more than weak convergence. Bounded features give an exponentially small probability for $\lambda_{\min}(Q_n)<\lambda_{\min}(Q)/2$. On its complement, the inverse is uniformly bounded, and the expansion remainder converges in $L^2$ using fourth moments of empirical averages; bounded conditional Gaussian moments provide those moments. On the exceptional event, $\|(Q_n+\lambda I/n)^{-1}\|\le n/\lambda$. Conditional moments of $h_n$ are uniformly bounded because the features, signal and noise variance are bounded. Thus the exceptional contribution is bounded by a polynomial in $n$ times an exponentially small probability and tends to zero. The expansion therefore holds in $L^2$ as well. Taking variances yields $n\tau_n^2(x)\to v(x)$. Slutsky's theorem replaces $\sqrt{v(x)/n}$ in the conditional bootstrap limit by $\tau_n(x)$, proving Eq.~\eqref{eq:bootstrap-assumption}. Proposition~\ref{prop:bridge} completes the result. None of these arguments assumes that $\mu$ lies in the feature span.
\end{proof}
The ridge argument specializes pairs-bootstrap regression \citep{freedman1981bootstrap}; misspecification is allowed. Floors and stabilizers must vanish relative to the target SD for ratio consistency.

\paragraph{Robust aggregation.}
\begin{proposition}[Replacement breakdown of bootstrap MAD]
\label{prop:breakdown}
For $B\ge2$ and midpoint sample medians, the MAD explosion replacement-breakdown fraction across prediction values is $\lfloor(B+1)/2\rfloor/B$, whereas one replacement can make SD unbounded.
\end{proposition}

\begin{proof}
For $B\ge2$, replacing one prediction by an unbounded value makes SD unbounded. For MAD, if at most $r=\lfloor(B-1)/2\rfloor$ values are replaced, a strict majority of original bounded values remains; the median and a majority of absolute deviations remain bounded. Conversely, for $B=2h+1$, keep $h$ bounded values and replace the rest by $M,2M,\ldots,(h+1)M$. The median is $M$ for sufficiently large $M$ and at least $h+1$ deviations diverge. For $B=2h$, replace $h$ values by $M$; the midpoint median and the central deviations diverge. This proves the explosion threshold. It is a statement about prediction-value replacement at a fixed location. An anomalous training observation can affect many bootstrap fits, so this argument does not transfer directly to training-label contamination.
\end{proof}

\subsubsection{Uniform measurement and estimated compatibility budgets}
\label{app:uniform-ridge}
The following result strengthens the pointwise bridge for the fixed-feature regression model used in the controlled studies. Feature dimension is fixed as $n$ grows.

\begin{proposition}[Uniform MAD consistency for fixed-feature ridge]
\label{prop:uniform-ridge}
Under Corollary~\ref{cor:ridge}, let $\calX$ be compact and $\psi:\calX\to\R^{d_\psi}$ continuous and bounded, and suppose $\inf_{x\in\calX}v(x)>0$. Draw $B_n\to\infty$ conditionally independent pairs-bootstrap coefficient vectors and compute prediction MAD using the exact normal-reference multiplier. Then Eq.~\eqref{eq:uniform-mad} holds. If $\sqrt n(f_{0,n}+\varepsilon_n)\to_p0$, it also holds with $a_{B_n}$ replaced by $t_{B_n}$, and
\[
\|\log t_{B_n}-\log\tau_n\|_\infty\xrightarrow{p}0.
\]
\end{proposition}

\begin{proof}
Write $V=Q^{-1}\Omega Q^{-1}$. Positive conditional noise variance and $Q\succ0$ imply $V\succ0$. The coefficient expansion and its $L^2$ remainder in the proof of Corollary~\ref{cor:ridge} give
\[
n\operatorname{Cov}(\hat\beta_n)\to V,\qquad
\mathcal L_*\{\sqrt n(\hat\beta_n^*-\hat\beta_n)\}\Rightarrow N(0,V)
\]
in probability for the conditional law. Because the coefficient dimension is fixed, covariance convergence holds in operator norm. Bounded $\psi$ and $\inf v>0$ consequently imply
\[
\sup_x\left|\frac{\sqrt n\tau_n(x)}{\sqrt{v(x)}}-1\right|\to0.
\]

Let $Z_n^*=V^{-1/2}\sqrt n(\hat\beta_n^*-\hat\beta_n)$ and
$u(x)=V^{1/2}\psi(x)/\sqrt{v(x)}$, a unit vector. The conditional vector convergence implies
\begin{equation}
\sup_{\|u\|=1,z\in\R}|\Pp_*(u^\top Z_n^*\le z)-\Phi(z)|\to_p0.
\label{eq:uniform-projections}
\end{equation}
To see uniformity, restrict $Z_n^*$ to a large ball by tightness and cover the unit sphere by a finite net. Changing the direction by at most $\delta$ changes the projection on that ball by at most its radius times $\delta$. Gaussian projection CDFs are uniformly continuous and all equal $\Phi$; scalar convergence on the finite net, followed by decreasing $\delta$ and increasing the radius, gives Eq.~\eqref{eq:uniform-projections}. Conditional convergence in probability is handled by taking an almost surely convergent subsubsequence of every subsequence.

Conditional on the data, halfspaces in fixed-dimensional coefficient space have finite VC dimension. Their distribution-free uniform empirical bound gives
\[
\sup_{u,z}\left|B_n^{-1}\sum_b\mathbf1\{u^\top Z_{nb}^*\le z\}
-\Pp_*(u^\top Z_n^*\le z)\right|\to_p0.
\]
Combining the two displays, the empirical projection medians converge uniformly to zero, since $\Phi$ is strictly increasing at zero. The empirical CDFs of absolute projections converge uniformly to $2\Phi(z)-1$ for $z\ge0$, so their medians converge uniformly to $\Phi^{-1}(3/4)$. Centering each projection at its own empirical median changes every absolute deviation by at most that median's absolute value. The order-statistic median is 1-Lipschitz in this perturbation. Thus the centered MADs also converge uniformly. Restoring $\sqrt{v(x)/n}$ and the variance normalization proves Eq.~\eqref{eq:uniform-mad}.

The stabilized map differs from raw MAD by at most $f_{0,n}+\varepsilon_n$. The lower bound on $v$ makes this difference uniformly negligible relative to $\tau_n$. A uniformly vanishing relative error is eventually smaller than $1/2$ with probability tending to one, where $|\log(1+z)|\le2|z|$. This proves the log-map claim.
\end{proof}

\paragraph{Propagation to compatibility.}
Compare the estimated and reference maps at the same realized center $\hat f_n$ and response law. Multiply both maps by $\sqrt n$; this leaves their ratios and compatibility envelopes unchanged and keeps the normalized reference bounded above and away from zero. For any compact level range $[p_0,p_1]\subset(0,1)$, bounded signal and Gaussian noise bounded above and away from zero imply a common conditional-CDF Lipschitz constant and an $O_p(1)$ upper bound on the required radii, since the fitted coefficient vector converges in probability. Proposition~\ref{prop:map-stability} therefore gives, for every fixed finite $\beta$,
\[
\sup_{p\in[p_0,p_1]}|A^{t_{B_n}}_\beta(p)-A^{\tau_n}_\beta(p)|\to_p0.
\]
If the reference budget curves cross $t$ in the interior with a common positive inverse-regularity constant, their optimal levels also differ by $o_p(1)$. A positive optimal level at a flat or boundary crossing requires separate analysis. This result connects a concrete learner's uniform source measurement to its compatibility diagnostic. Fixed bootstrap counts, nonvanishing floors and unrestricted monotone transformations remain finite-experiment choices outside this asymptotic connection.

\paragraph{From observed responses to a diagnostic.}
For a fixed positive map, an estimated conditional CDF can give an uncertainty bracket under an explicit estimation assumption. Suppose $\sup_{x,v}|\widehat H_x(v)-H_x(v)|\le\delta$, and $\delta<p<1-\delta$. Define $r^-_p=\widehat H_x^{-1}(p-\delta)$ and $r^+_p=\widehat H_x^{-1}(p+\delta)$, with finite positive radii. The generalized-inverse inequalities give $r^-_p\le r_p\le r^+_p$. Applying the monotone envelope construction yields $W^-_p\le W_p\le W^+_p$. Consequently
\begin{equation}
\E\widehat H_X(W^-_p(X))-\delta
\le A_\beta(p)\le
\E\widehat H_X(W^+_p(X))+\delta.
\label{eq:estimated-budget}
\end{equation}
If the expectations are replaced by averages over $N$ independent covariates, for $M$ levels fixed before evaluation the additional simultaneous error is at most $e_N=\sqrt{\log(4M/\gamma)/(2N)}$ with probability at least $1-\gamma$, conditional on the fitted functions. This follows by applying Hoeffding's inequality to the $2M$ bounded integrands and a union bound. An upper endpoint at most $t$ certifies feasibility; a lower endpoint above $t$ certifies infeasibility, on the CDF-error event. The requirement is a uniform conditional-distribution error bound, supplied by a response model and its assumptions.

A simpler observation-based check evaluates fixed intervals on preselected groups in an independent test sample. Conditional on a group's count, its covered count is binomial with the group-average coverage probability. Exact binomial intervals, adjusted for the number of groups, quantify uncertainty without specifying $H_x$. Appendix~\ref{app:multivariate} reports this check alongside the known-law diagnostic. It evaluates the chosen intervals at group resolution; the oracle characterizes the best widths available from the map.

\subsection{Response compatibility and attainable coverage}
\label{app:attainability}
All conditional guarantees in this section are almost sure under the design distribution. For finite grids, every node has positive quadrature weight, so the essential extrema are ordinary extrema. Work on a standard measurable covariate space with measurable conditional CDFs. Assume $0<h_{\min}\le h(x)\le h_{\max}<\infty$, continuous $H_x$ with $H_x(0)=0$ and $H_x(v)\to1$, and $0<r_{\min}\le r_p(x)\le r_{\max}<\infty$ at each level used. Generalized inverse quantiles then satisfy $H_x(r_p(x))=p$ and $H_x(w)\ge p$ iff $w\ge r_p(x)$. These assumptions concern the realized center and the response distribution, not Gaussianity or input dimension.

\subsubsection{Least width in the transform class}
For finite $\beta$, define $g_p(u)=\mathrm{ess\,sup}_x r_p(x)\min\{1,(u/h(x))^\beta\}$. Each function in the supremum is positive, nondecreasing and obeys Eq.~\eqref{eq:elastic-class}; taking a supremum preserves both inequalities. The boundedness assumptions ensure $g_p$ is finite and positive. Its log-slope inequality gives continuity in $u$, hence measurability. The function $W_{\beta,p}=g_p\circ h$ dominates $r_p$ almost surely. One way to justify domination without assuming that individual covariates have positive probability is to partition the bounded log-map range into arbitrarily short intervals. Within a bin of log-width $\epsilon$, the envelope is at least $e^{-\beta\epsilon}$ times the essential supremum of $r_p$ in that bin. Letting $\epsilon\downarrow0$ on countable refining partitions proves $W_{\beta,p}\ge r_p$ almost surely. For $\beta=0$ this is the constant essential supremum directly.

Conversely, every $w=g(h)$ in the class satisfying $w\ge r_p$ almost surely obeys
\[
\begin{aligned}
w(z)&\ge w(x)\min\{1,[h(z)/h(x)]^\beta\}\\
&\ge r_p(x)\min\{1,[h(z)/h(x)]^\beta\}.
\end{aligned}
\]
for almost every $x$. Taking the essential supremum proves $w\ge W_{\beta,p}$. Thus the envelope is the componentwise least feasible majorant, not merely a pointwise bound that may fail to coexist across locations.

For unrestricted monotone transforms, use $g_p(u)=\mathrm{ess\,sup}_{h(X)\le u}r_p(X)$ on the observed map range. This running essential supremum is nondecreasing and dominates $r_p(X)$ almost surely. For a direct argument, at any rational level $v$, the event $r_p(X)>v$ has a nonzero cumulative mass below its own realized map value almost surely conditional on that event; hence it cannot also satisfy $g_p(h(X))<v$. A countable union over $v$ establishes domination. Exact map ties therefore share the largest required radius on that level set. Extend the function positively and monotonically outside the observed map range if needed. The same least-majorant property follows.

\subsubsection{Necessity, sufficiency, and attainability}
Necessity follows from the least-majorant property and monotonicity of $H_x$: a width with conditional coverage at least $p$ must satisfy $t=\E H_X(w(X))\ge A_\beta(p)$. For sufficiency, suppose $A_\beta(p)\le t$. The function $a\mapsto\E H_X(aW_{\beta,p}(X))$ is continuous by dominated convergence, starts at a value at most $t$ when $a=1$, and tends to one as $a\to\infty$. A finite multiplier $a\ge1$ therefore attains $t$. Multiplication preserves the transform class and cannot reduce local coverage below $p$.

Taking the supremum over feasible levels gives Eq.~\eqref{eq:frontier}. Suppose $p_\beta^*>0$ and the assumptions also hold at that level. If the supremum is not already in the feasible set, choose feasible $p_n\uparrow p_\beta^*$. Generalized inverse quantiles satisfy $r_{p_n}(x)\uparrow r_{p_\beta^*}(x)$ almost surely. For example, their limit cannot lie below $r_{p_\beta^*}$: any intermediate radius would then have CDF at least every $p_n$, hence at least $p_\beta^*$, contradicting the quantile definition. Countable increasing suprema commute with the essential supremum in the envelope, so $W_{\beta,p_n}\uparrow W_{\beta,p_\beta^*}$. This argument also applies to the monotone-class kernel. Continuity of $H_x$ and bounded convergence yield $A_\beta(p_\beta^*)=\lim_n A_\beta(p_n)\le t$. The sufficiency argument supplies a finite multiplier attaining exact marginal coverage and local coverage at least $p_\beta^*$. Thus attainment does not require a continuous crossing. The stronger equality $A_\beta(p_\beta^*)=t$ ensures that the unscaled envelope itself exhausts the budget. Our finite-grid computations verify this equality numerically. The boundary $p_\beta^*=t$ follows from the same argument.

The exact-coverage corollary follows because $H_X(w(X))\ge t$ almost surely and its expectation is $t$, forcing equality almost surely. Under strictly increasing $H_x$ at its $t$-quantile, $w=r_t$. If $H_x$ has a plateau at probability $t$, replace equality with membership in the corresponding quantile-level interval; uniqueness is needed for the equality formulation. The evaluated response laws have unique positive-level quantiles. This qualifier is distinct from continuity of a CDF alone.

\subsubsection{Finite-grid computation and independent certificates}
Sort map values as $h_1\le\cdots\le h_G$, and write $\ell_i=\log r_p(x_i)$ and $s_i=\log h_i$. For finite $\beta$,
\[
\log W_j=\max\left\{\max_{i\le j}\ell_i,\ \beta s_j+\max_{i\ge j}(\ell_i-\beta s_i)\right\}.
\]
Prefix and reversed suffix maxima evaluate this expression. For $\beta=\infty$, use the prefix maximum through the end of the equal-map block. Positive grid weights determine $A_\beta(p)$; scalar bisection then brackets the optimum. On a finite grid the ratio and lower-width constraints are linear in $w$; independent linear programs minimizing a positive sum of widths recover the same least vector. Numerical validation is reported in Appendix~\ref{app:compatibility-protocol}.

These numerical certificates apply to the quadrature distribution. We separately reevaluate the fitted cubic functions and independent reference moments at 800 and 1,600 points, rather than interpolate the 400-point maps. Grid agreement is a sensitivity check, not a certified continuous-support optimum. Minimum conditional coverage is especially sensitive to design boundaries and rare regions, so it is reported alongside the earlier mean error $J$, subgroup coverage and interval score, without treating those criteria as interchangeable.

\subsubsection{Affine subclass on the same criterion}
For each focal center and map, exact population calibration parameterizes affine widths by $0\le c\le c_{\max}$ and nonincreasing $q(c)$. Here $c_{\max}$ is the constant-width solution $\E H_X(c_{\max})=t$. For an offset interval $[a,b]$, every feasible width is at most $b+q(a)h(x)$. Hence
\[
\sup_{c\in[a,b]}\min_x C_x(c,q(c))
\le\min_x H_x(b+q(a)h(x)).
\]
Evaluated feasible candidates give a lower bound. We bisect all intervals whose upper bound exceeds the best candidate by more than $10^{-4}$, certifying the best minimum coverage to .01 percentage points. This compares nested families on the same objective. The resulting width need not minimize mean error $J$ or length; their achieved values remain separately reported.

\subsubsection{Stability under map estimation}
\label{app:map-stability}
Pointwise consistency of bootstrap MAD does not control a worst-location criterion. The following deterministic bound identifies the stronger condition needed to connect source measurement to response compatibility. It holds at a fixed realized center and response law.
\begin{proposition}[Finite-growth stability under uniform relative map error]
\label{prop:map-stability}
Fix $0\le\beta<\infty$ and two positive bounded maps $h,\widetilde h$, bounded away from zero, with $\|\log\widetilde h-\log h\|_\infty\le\epsilon$ in the essential norm. At a fixed $p>0$, suppose the assumptions of Theorem~\ref{thm:attainability} hold and $r_p\le R_p$ almost surely. Write $W^h_p,A^h(p)$ for its envelope and expected coverage. Then
\begin{equation}
\begin{aligned}
e^{-2\beta\epsilon}W^h_p&\le W^{\widetilde h}_p\le e^{2\beta\epsilon}W^h_p,\\
\|W^{\widetilde h}_p-W^h_p\|_\infty
&\le R_p(1-e^{-2\beta\epsilon}).
\end{aligned}
\label{eq:map-stability}
\end{equation}
If $|H_x(u)-H_x(v)|\le L|u-v|$ uniformly for $u,v\in[0,R_p]$, then
\[
|A^{\widetilde h}(p)-A^h(p)|\le L R_p(1-e^{-2\beta\epsilon}).
\]
\end{proposition}
\begin{proof}
For almost every pair $(x,z)$, perturbing the two log-map values changes $\beta[\log h(z)-\log h(x)]$ by at most $2\beta\epsilon$. The log-kernel is the minimum of this expression and zero, a 1-Lipschitz operation. Exponentiating and taking essential suprema gives the multiplicative bounds. Both envelopes are bounded above by $R_p$. If one exceeds the other, the smaller is at least $e^{-2\beta\epsilon}$ times the larger, proving the absolute bound. Applying the conditional-CDF Lipschitz bound and taking expectation proves the last inequality.
\end{proof}

If a common bound $d$ on the last display holds for all levels in $(0,t]$, the feasible-level sets give
\[
\begin{aligned}
p^*_{\widetilde h}&\ge\sup(\{0\}\cup\{p\in(0,t]:A^h(p)\le t-d\}),\\
p^*_{\widetilde h}&\le\sup(\{0\}\cup\{p\in(0,t]:A^h(p)\le t+d\}).
\end{aligned}
\]
Converting this budget bracket to a numerical error in $p^*$ requires an inverse-regularity condition on $A^h$. For example, near an interior crossing $p^*$, if $A^h(p)-t\ge m(p-p^*)$ to its right and $t-A^h(p)\ge m(p^*-p)$ to its left, for $m>0$, the bracket has radius at most $d/m$ whenever both endpoints lie in that neighborhood. Monotonicity controls levels beyond it.

For Gaussian responses with $\eta(x)\ge\eta_{\min}>0$, one may take $L=\sqrt{2/\pi}/\eta_{\min}$, including realized center error. The proposition therefore supplies a conditional route from uniform log-map convergence to compatibility-budget convergence. Proposition~\ref{prop:bridge} establishes only pointwise convergence and does not supply that premise. Floors, finite bootstrap counts and reference-map uncertainty also remain part of the empirical measurement problem. No finite-$\beta$ bound here applies to $\mathcal G_\infty$, where small map changes can alter order and ties.

\subsection{Additional representation certificates}
\label{app:source-certificates}
\begin{proposition}[Relative scale, including concordant ordering]
\label{prop:relative}
Consider two groups with exact centers and $Y-\mu=\eta_g Z$, where $Z$ has mean zero and unit variance and $G(u)=\Pp(|Z|\le u)$ is continuous and strictly increasing for $u\ge0$. Let $p=\Pp(H)\in(0,1)$, $r=\eta_H/\eta_L>1$, and $k=h_H/h_L>0$. If $w_g=g(h_g)$ with $g\in\mathcal G_\beta$, and marginal coverage is exactly $t$, set
\begin{equation}
R_0=\frac{r}{\max(1,k^\beta)}.
\end{equation}
If $R_0>1$, then $C_H\le G(u_0)<t$, where
\begin{equation}
pG(u_0)+(1-p)G(R_0u_0)=t.
\label{eq:relative-root}
\end{equation}
\end{proposition}
Thus $1<k<r$ already forces a deficit when $\beta=1$: reversing the source ordering is unnecessary. For example, $h\propto\eta^\gamma$, $0<\gamma<1$, gives $R_0=r^{1-\gamma}$. Increasing bootstrap precision or training size while preserving this relative shape cannot remove that incompatibility. The Gaussian opposing-order case follows by taking $G(u)=2\Phi(u)-1$.

Group averages alone cannot apply this result to a continuously varying map. The next bound uses the entire map and retains the realized center error. Put $H_x(v)=\Pp\{|Y-f(x)|\le v\mid X=x\}$ and
\begin{equation}
\begin{aligned}
a_x(z)&=\min\{1,[h(z)/h(x)]^\beta\},\\
\Psi_x(v)&=\E_{X'} H_{X'}(v a_x(X')).
\end{aligned}
\end{equation}
Here $X'$ is an independent covariate with the same design distribution as $X$.
\begin{proposition}[Continuous source-to-coverage envelope]
\label{prop:envelope}
Fix any covariate dimension, center $f$ and positive map $h$. Assume $H_x$ is continuous and each equation $\Psi_x(v_x)=t$ has a unique finite solution. Every width $w=g(h)$ with $g\in\mathcal G_\beta$ and $\E C_X=t$ satisfies
\begin{equation}
\begin{aligned}
C_x&\le U_x:=H_x(v_x),\\
\E|C_X-t|&\ge2\E(t-U_X)_+,\\
\E(C_X\mid X\in A)&\le\E(U_X\mid X\in A).
\end{aligned}
\label{eq:envelope}
\end{equation}
\end{proposition}
This bound requires the conditional response law for evaluation, but neither Gaussian noise nor a correct center for validity. It quantifies the response information that a restricted use of a source map cannot express. It also applies to sensitivity-normalized scores without an offset. It does not apply automatically to response-quantile endpoints, arbitrary superlinear transformations, or location-dependent calibration. If marginal coverage is $t'>t$, recompute $\Psi_x(v_x)=t'$; the displayed error bound is for deviations from that same $t'$. The exact-$t$ conclusion is not a lower bound for all conservative intervals.

\label{app:source-general}
\begin{proof}[Proof of Proposition~\ref{prop:relative}]
Let $u=w_H/\eta_H$ and $R=\eta_Hw_L/(\eta_Lw_H)$. If $k\ge1$, Eq.~\eqref{eq:elastic-class} gives $w_H/w_L\le k^\beta$; if $k<1$, monotonicity gives $w_H/w_L\le1$. Thus $R\ge R_0$. Exact marginal coverage implies $t=pG(u)+(1-p)G(Ru)\ge pG(u)+(1-p)G(R_0u)$. Strict increase gives $u\le u_0$. If $R_0>1$, then $G(R_0u_0)>G(u_0)$, so $G(u_0)<t$. The argument uses the absolute-noise CDF, not a Gaussian density. For $k\ge1$, the bound is sharp for $g(h)=a h^\beta$ with a calibrated positive multiplier; for $k<1$, constant width attains the ratio bound. Positive mixtures $g(u)=\sum_j a_j u^{b_j}$, $a_j\ge0$, $0\le b_j\le\beta$, not all zero, satisfy the defining ratio inequality term by term.
\end{proof}
\begin{proof}[Proof of Proposition~\ref{prop:envelope}]
For every anchor $x$ and location $z$, Eq.~\eqref{eq:elastic-class} implies $w(z)\ge w(x)a_x(z)$. Monotonicity of the conditional coverage function yields
\[
t=\E H_X(w(X))\ge\E H_X(w(x)a_x(X))=\Psi_x(w(x)).
\]
Continuity and the unique crossing at $v_x$ imply $w(x)\le v_x$, hence $C_x\le U_x$. Because $\E(C_X-t)=0$, $\E|C_X-t|=2\E(t-C_X)_+\ge2\E(t-U_X)_+$. Conditional integration gives the group bound. The pointwise upper envelopes need not be jointly attainable by one function $g$; this is one reason the resulting lower bound can be loose. Conditioning on a fitted center and map is essential. No dimension restriction, residual symmetry, or Gaussianity enters this proof. Existence and uniqueness can be ensured, for example, by strictly increasing continuous conditional absolute-residual CDFs and positive finite scale ratios. The evaluated Gaussian, Laplace and centered-exponential cases have a unique crossing at the levels used here; differentiability is needed only for the separate offset derivative.

For a conservative marginal level $t'>t$, replace $t$ throughout the envelope construction by $t'$. For deviations from a different target $t$, a generally valid consequence is $\E|C_X-t|\ge\E(t-U_X(t'))_+$, without the factor two. We do not use the exact-marginal envelope to certify the finite-calibration intervals that have different realized marginal coverage.
\end{proof}
\paragraph{Moment-preserving response changes.}

Conditional on the training covariates, any independent training-label errors with the same zero means and variances have the same fitted mean $m_{\boldsymbol X}$ and covariance term $v_{\boldsymbol X}$. The law of total variance then preserves $\tau^2$, while the deterministic ridge bias is also unchanged. This is an exact consequence of the linear-smoother identity, not a new variance-decomposition theorem. It supplies a controlled intervention that isolates higher response moments from training-SD changes. With $Z=E-1$, $E\sim\mathrm{Exp}(1)$, $\E Z=0$, $\mathrm{Var}(Z)=1$. At $u\ge1$, $\Pp(|Z|\le u)=1-e^{-(u+1)}$, so the 90\% symmetric radius is $\log 10-1$. A Gaussian radius is $\Phi^{-1}(.95)$. At the same variance and training-SD target, these are different; a map of training SD alone cannot identify both response shapes. This statement concerns the SD target, not equality of finite-sample fitted-prediction distributions or bootstrap MADs.

\paragraph{Gaussian specialization and a training-sensitivity example.}
\label{app:allocation-proof}
For exact-center Gaussian responses, put $z_\alpha=\Phi^{-1}(1-\alpha/2)$. The exact-local-coverage condition reduces to $c+qh(x)=z_\alpha\eta(x)$; the opposing-order deficit is the $G(u)=2\Phi(u)-1$ case of Proposition~\ref{prop:relative}. These are specializations of the preceding results rather than separate representation criteria.

Take $\eta_H>\eta_L$ and let $X\in\{H,L\}$, with probabilities $p_g\in(0,1)$, fixed group means $\mu_g$, and Gaussian conditional variances $\eta_g^2$. The learner uses the training response mean within each group; when a group is empty, define its estimate to be zero. Conditional on its count $N_g>0$, the estimate has mean $\mu_g$ and variance $\eta_g^2/N_g$. Therefore
\begin{equation}
\tau_n^2(g)=\eta_g^2\E\{N_g^{-1}\mathbf1_{N_g>0}\}
+\mu_g^2\mathrm{Var}(\mathbf1_{N_g>0}).
\end{equation}
Binomial concentration around $np_g$ implies $n\E\{N_g^{-1}\mathbf1_{N_g>0}\}\to1/p_g$; the empty-group term decays exponentially. Hence $\sqrt n\tau_n(g)\to h_g=\eta_g/\sqrt{p_g}$. If $p_H/p_L>(\eta_H/\eta_L)^2$, then $h_H<h_L$ and eventually the same ordering of the finite-$n$ SDs. At equality the limiting shapes tie, so the obstruction applies to that limiting oracle shape, without asserting the finite-$n$ ordering. For $(p_H,p_L)=(.9,.1)$ and $(\eta_H,\eta_L)=(2,1)$, $h_H\simeq2.108<h_L\simeq3.162$. Global scale invariance allows any common multiplier of $h$ without changing calibrated widths. The population example uses an exact prediction center to isolate allocation; it does not assert that finite-training group means equal their population means.

\paragraph{Gaussian coverage perturbations.}
For Gaussian intervals at the same location,
\begin{equation}
|C_x(f,w)-C_x(\tilde f,\tilde w)|\le\sqrt{2/\pi}\frac{|f-\tilde f|+|w-\tilde w|}{\eta(x)}.
\label{eq:coverage-stability}
\end{equation}

Write $C_x(f,w)=\Phi((f+w-\mu)/\eta)-\Phi((f-w-\mu)/\eta)$. The standard normal density is bounded by $1/\sqrt{2\pi}$. Applying the mean-value bound to both endpoints gives Eq.~\eqref{eq:coverage-stability}. The bound also controls the difference between expected local absolute coverage errors by integrating its right side. It is deliberately uniform and can be loose for small center errors because symmetric Gaussian coverage is locally even in center error.

\subsection{Offset direction and the selection objective}
\label{app:offset-theory}
\label{app:quantitative}
\paragraph{Population derivative.}

Where conditional response densities exist at both endpoints, $D_x=p_{Y\mid x}(f(x)+w(x))+p_{Y\mid x}(f(x)-w(x))$. Differentiating $\E H_X(c+q(c)h(X))=t$ yields $\E[D_X(1+q'h(X))]=0$, proving Eq.~\eqref{eq:direction}. The absolute-error derivative follows by the chain rule wherever $C_X\ne t$ and dominated differentiation holds. At equality points, the right derivative contributes $|C'_X|$. Centered-exponential density has a support boundary; formulas apply off endpoint crossings, while one-sided derivatives or direct CDF evaluation handle crossings. The Gaussian stability result retained below is not asserted unchanged for arbitrary densities.

The chain rule gives Eq.~\eqref{eq:Jdirection} when the equality set has probability zero. On equality locations, the right derivative of the absolute error contributes $|C'_x|$ instead of $\operatorname{sign}(C_x-t)C'_x$. These nonnegative kink contributions must not be omitted, particularly for an exact noise map at $c=0$. The derivative controls local direction; its integral along an absolutely continuous active path controls the finite offset change. Finite-sample score-rank paths obey the earlier discrete pivot identity, which is distinct from the population boundary-density pivot.

For the exact-center Gaussian model $Y\mid X=x\sim N(\mu(x),\eta^2(x))$ with $f=\mu$, compatibility is insufficient if the offset is optimized for marginal average length. The next result uses an ideal response-noise map, isolating the tuning objective from source-map estimation.
\begin{proposition}[Length pressure with a perfect noise map]
\label{prop:length-pressure}
Assume $0<\eta_{\min}\le\eta(X)\le\eta_{\max}<\infty$ and set $h=\eta$. Let $q(c)$ maintain exact population marginal coverage near $c=0$, and write $L(c)=\E\{2c+2q(c)\eta(X)\}$. Then $q(0)=z_\alpha$ and the right derivatives satisfy
\begin{equation}
\begin{aligned}
q'(0)&=-\E\{1/\eta(X)\},\\
L'(0+)&=2[1-\E\eta(X)\E\{1/\eta(X)\}],\\
C'_x(0+)&=2\phi(z_\alpha)[1/\eta(x)-\E\{1/\eta(X)\}].
\end{aligned}
\label{eq:length-pressure}
\end{equation}
Expected length strictly decreases for nonconstant $\eta$. Locations with $\eta(x)>1/\E(1/\eta)$ lose coverage immediately.
\end{proposition}
At $c=0$ this ideal map gives exact local coverage; a positive offset can reduce marginal average length by making coverage less balanced. This result concerns population calibration with an exact center. The finite-sample coverage gate is an additional selection heuristic, not its premise. The representation criterion and this derivative distinguish a width-family limitation from an objective limitation. Source recovery should therefore be assessed separately from local coverage and a proper interval score.

\begin{proof}
Define $F(c,q)=\E G(c/\eta(X)+q)-(1-\alpha)$. At $(0,z_\alpha)$, $F=0$ and $\partial_qF=2\phi(z_\alpha)>0$. The bounded positive noise scale permits differentiation under expectation and the implicit-function theorem. Thus a differentiable local solution exists with $q(c)>0$, and
\begin{equation}
q'(0)=-\frac{\E\{2\phi(z_\alpha)/\eta(X)\}}{2\phi(z_\alpha)}=-\E(1/\eta).
\end{equation}
Differentiating the expected length and each conditional coverage gives Eq.~\eqref{eq:length-pressure}. Cauchy--Schwarz gives $\E\eta\E(1/\eta)\ge1$, with equality precisely when $\eta$ is almost surely constant. The strict decrease therefore occurs for every nonconstant bounded positive noise scale. This is a local result near zero, not a claim that every larger offset decreases length or that finite-sample tuning always chooses a harmful offset.
\end{proof}
\paragraph{Finite calibration and boundary cases.}
Theorem~\ref{thm:coverage} supplies finite-sample marginal validity. The population derivative requires a positive active multiplier and differentiation under expectation; it does not describe an atom at zero or a finite-sample rank switch. Proposition~\ref{prop:path} supplies the empirical piecewise-affine path. The numerical comparisons distinguish population recalibration from the actual final-calibration sample.

\section{Experimental Protocols}
\label{app:protocol}
This appendix specifies the common design for the mechanism experiments in Section~\ref{sec:experiments}. Study-specific neural, smooth-noise and multivariate settings appear in Appendix~\ref{app:extensions}; benchmark protocols appear in Appendix~\ref{app:results}.

\subsection{Primary signals, designs and learners}
The primary signal is $\mu(x)=x^3+.5x^2$. The misspecification signal is
\begin{equation}
\mu_{\rm spike}(x)=.6|x|+.4x+1.2\exp\{-((x-.3)/.06)^2\}.
\end{equation}
The cubic, linear and spline learners use bases $(1,x,x^2,x^3)$, $(1,x)$, and degree-three splines with ten equally spaced knots on $[-1,1]$, respectively. All use the fixed sum-loss penalty $.01I$, including the constant coefficient, and deterministic float64 linear algebra.

The design is piecewise uniform on segments separated at $\pm.25$. Uniform segment probabilities are $(.375,.25,.375)$ and concentrated probabilities are $(.1,.8,.1)$. Homoscedastic response SD is $.3$; the heteroscedastic profile is $.1$ centrally and $.6$ in the tails. Noise amplitude multiplies this profile by $a$. The primary 24 cells cross cubic training sizes $125,250,500,1000$ with the four regimes and add $a=.5,2$ at $n=250$. The spiky signal with linear and spline learners at $n=250,1000$ adds 16 cells. These 40 cells were specified before their outcomes.

\subsection{Data separation, tuning and reference construction}
Each cell has 40 independent evaluation repetitions, $B=50$, inner-calibration and tuning-evaluation folds of 100 observations each, and separate final-calibration and test sets of 200 each. Bootstrap indices are sampled from training observations only. Smaller training samples use nested prefixes; interventions share random streams within a repetition. Different repetition indices are independent. Reference, evaluated training, holdout and bootstrap streams are disjoint.

Let $\widehat\sigma_{Y,\rm tr}$ be training-response SD. The scale floor is $.01\widehat\sigma_{Y,\rm tr}$, the stabilizer is $10^{-8}\widehat\sigma_{Y,\rm tr}$, and the candidate offsets are $0,.05,\ldots,2$ times that SD. The gated rule chooses the shortest mean interval among candidates attaining nominal tuning coverage, with ties resolved by smaller $c$; if none qualifies, it maximizes coverage and then minimizes length. Length-only selection drops the coverage filter. Both rules retain independent final calibration. The $c=0$ control is fixed rather than tuned. Computations use the rounded MAD multiplier 1.4826; theory uses $1/\Phi^{-1}(3/4)$.

For 1,024 independent reference training designs, we integrate training-label noise analytically. Equation~\eqref{eq:linear} is estimated by the mean conditional variance plus the unbiased sample variance of conditional means. Thus the reference retains random-design variation under misspecification. Its two 512-design halves provide sensitivity checks; independent noisy fits provide an additional check. The saved signed bias estimates $-b(x)$, leaving RMS and absolute-bias diagnostics unchanged.

\subsection{Scale controls and evaluation metrics}
Raw maps are compared at 400 fixed locations by individual-map Spearman correlation, normalized-shape error and mean-scale ratio. Mean-map correlation is reported separately. Normalized-shape error is
\begin{equation}
\frac{1}{G}\sum_{g=1}^G\left|
\frac{a_B(x_g)}{\bar a_B}-\frac{\hat\tau(x_g)}{\bar{\hat\tau}}
\right|.
\end{equation}
Bars denote uniform-grid means. Map diagnostics use uniform-grid weights; interval metrics use the native design unless stated otherwise. The central region is $|x|\le.25$. Because design density is constant within the central region and within the tails, uniform within-region weights equal conditional design weights.

All matched controls retain the fitted center and held-out data. They use bootstrap MAD or SD, a constant map, a shuffled map, an independent training-SD reference, response SD, or a training-only residual scale. Shuffling permutes grid values before interpolation and can alter smoothness. The reference and response-SD maps use the known DGP. In the original focal cell, the floor affects .025\% of MAD grid values and none of the reference, response-SD, leverage or residual values; it does not explain their allocation differences. The floor-free control removes the floor but retains the stabilizer; a global rescaling of the entire stabilized denominator is a different operation.

For a training design matrix $\Psi$, put $A=\Psi^\top\Psi+.01I$. The leverage scale is
\begin{equation}
h_{\rm lev}(x)=\widehat\sigma_{Y,\rm tr}
\sqrt{\psi(x)^\top A^{-1}\Psi^\top\Psi A^{-1}\psi(x)}.
\end{equation}
It uses covariates and the model basis for spatial shape, with training-response SD only providing a global multiplier. It is a unit-noise conditional-variance control, not a density estimator. The residual control uses five training-only folds with fixed label-independent assignments. Each training observation receives an out-of-fold prediction from the same center learner; a fixed cubic spline (the earlier knot basis and sum penalty .01) regresses the log of $\max\{|Y_i-\hat f_{-i}(X_i)|/\widehat\sigma_{Y,\rm tr},10^{-4}\}$. We exponentiate its prediction after clipping to $[-12,12]$ and multiply by training-response SD. These fixed choices are not tuned on held-out labels.

For Gaussian responses, coverage is computed from the conditional response CDF around the realized fitted center. This removes fresh-response simulation error while retaining variation across training and calibration samples. Here $\eta$ includes the noise-amplitude multiplier. With $z_l=(l-\mu)/\eta$ and $z_u=(u-\mu)/\eta$, expected interval score is
\begin{equation}
\begin{aligned}
\operatorname{IS}_\alpha(l,u;x)={}&u-l+\frac{2}{\alpha}\big[
(l-\mu)\Phi(z_l)+\eta\phi(z_l)\\
&+(\mu-u)\Phi(-z_u)+\eta\phi(z_u)\big].
\end{aligned}
\end{equation}
For non-Gaussian interventions we use the corresponding CDF and integrated tail loss. Local coverage error is $J=\E|C_X-.9|$, distinguished from mean tail coverage and minimum conditional coverage.

\subsection{Uncertainty and finite-bootstrap diagnostics}
Student-$t$ intervals use independent evaluation repetitions, paired across matched maps and rules. They condition on the saved independent reference and evaluated locations. Unless stated otherwise, intervals are unadjusted descriptive comparisons. Reference splitting and grid refinement assess different uncertainty sources; neither is included automatically in the repetition interval. The four primary multivariate class contrasts use the multiplicity adjustment stated in Appendix~\ref{app:multivariate}.

At a fixed location, independent bootstrap blocks conditional on training data give
\begin{equation}
\mathrm{Var}(M_B)=\E_{\calD}\mathrm{Var}_*(M_B\mid\calD)
+\mathrm{Var}_{\calD}\E_*(M_B\mid\calD).
\label{eq:bootstrap-mc}
\end{equation}
With $K$ blocks per training sample, estimate the first term by mean within-training sample variance. Estimate the second by the variance of block means across training samples minus the first estimate divided by $K$. Average components over locations before forming the Monte Carlo fraction. Negative finite-sample second-component estimates are retained. This decomposition concerns finite-$B$ MAD variability, not bootstrap approximation bias or reference error.

The reproducibility records retain seeds, raw data, fitted coefficients or weights, bootstrap indices, predictions and interval endpoints. Numerical checks compare saved results with independent CPU calculations. The numerical validation retains the original study-specific precision and reference-sensitivity checks.

\section{Detailed Mechanism Evidence}
\label{app:mechanisms}
This appendix supports Sections~\ref{sec:estimation}--\ref{sec:selection}. Source estimation, representable widths and selection are evaluated with distinct criteria and matched controls.

\subsection{Source estimation and response-law interventions}
\label{app:source-visualizations}
Table~\ref{tab:all-interventions} retains every primary setting, including misspecification. Table~\ref{tab:primary} separates spatial rank agreement, its between-training range, and absolute scale agreement at $n=250$. The two reference halves differ by .13--2.65\% in grid-mean relative absolute scale, despite rank correlations of at least .994.
\begin{table*}[t]
\centering
\caption{Controlled cubic learner at $n=250$: reference scale averaged over a common uniform grid; single-training-sample MAD correlations across 40 repetitions; central 80\% range; mean raw MAD/reference scale ratio; inactive final local term. Raw maps have no floor.}
\label{tab:primary}
\small
\begin{adjustbox}{max width=\linewidth}
\begin{tabular}{@{}lrrrrr@{}}
\toprule
Regime & Mean $\tau$ & Mean $\rho$ & 10--90\% $\rho$ & Scale ratio & $q=0$ (\%) \\
\midrule
Hom./uniform & 0.037 & 0.653 & [0.46, 0.83] & 0.98 & 40.0 \\
Hom./concentrated & 0.055 & 0.939 & [0.89, 0.99] & 0.97 & 42.5 \\
Het./uniform & 0.066 & 0.823 & [0.72, 0.93] & 1.00 & 15.0 \\
Het./concentrated & 0.092 & 0.978 & [0.95, 0.99] & 0.95 & 5.0 \\
\bottomrule
\end{tabular}
\end{adjustbox}
\end{table*}

\begin{table*}[p]
\centering\small
\caption{All 40 intervention cells. Correlation and shape error average over 40 evaluations. Shape error compares maps normalized by their uniform-grid means. The final column is a percentage.}\label{tab:all-interventions}
\begin{adjustbox}{max width=\textwidth}
\begin{tabular}{@{}lrlrrrrrr@{}}
\toprule
Signal/learner & $n$ & Regime & Noise & $\bar\tau$ & Bias RMS & $\rho$ & Shape error & $q=0$ \\
\midrule
cubic/cubic & 1000 & Het./concentrated & 1 & 0.045 & 0.000 & 0.986 & 0.136 & 5 \\
cubic/cubic & 1000 & Het./uniform & 1 & 0.033 & 0.000 & 0.842 & 0.125 & 28 \\
cubic/cubic & 1000 & Hom./concentrated & 1 & 0.027 & 0.000 & 0.958 & 0.132 & 42 \\
cubic/cubic & 1000 & Hom./uniform & 1 & 0.018 & 0.000 & 0.602 & 0.123 & 40 \\
cubic/cubic & 125 & Het./concentrated & 1 & 0.139 & 0.002 & 0.970 & 0.215 & 10 \\
cubic/cubic & 125 & Het./uniform & 1 & 0.095 & 0.001 & 0.776 & 0.144 & 25 \\
cubic/cubic & 125 & Hom./concentrated & 1 & 0.082 & 0.002 & 0.911 & 0.213 & 40 \\
cubic/cubic & 125 & Hom./uniform & 1 & 0.053 & 0.001 & 0.604 & 0.144 & 42 \\
cubic/cubic & 250 & Het./concentrated & 0.5 & 0.046 & 0.001 & 0.978 & 0.172 & 5 \\
cubic/cubic & 250 & Het./concentrated & 1 & 0.092 & 0.001 & 0.978 & 0.172 & 5 \\
cubic/cubic & 250 & Het./concentrated & 2 & 0.185 & 0.001 & 0.978 & 0.171 & 5 \\
cubic/cubic & 250 & Het./uniform & 0.5 & 0.033 & 0.000 & 0.823 & 0.134 & 15 \\
cubic/cubic & 250 & Het./uniform & 1 & 0.066 & 0.000 & 0.823 & 0.134 & 15 \\
cubic/cubic & 250 & Het./uniform & 2 & 0.133 & 0.000 & 0.823 & 0.134 & 18 \\
cubic/cubic & 250 & Hom./concentrated & 0.5 & 0.027 & 0.001 & 0.939 & 0.170 & 38 \\
cubic/cubic & 250 & Hom./concentrated & 1 & 0.055 & 0.001 & 0.939 & 0.170 & 42 \\
cubic/cubic & 250 & Hom./concentrated & 2 & 0.110 & 0.001 & 0.939 & 0.170 & 42 \\
cubic/cubic & 250 & Hom./uniform & 0.5 & 0.018 & 0.000 & 0.653 & 0.132 & 40 \\
cubic/cubic & 250 & Hom./uniform & 1 & 0.037 & 0.000 & 0.653 & 0.132 & 40 \\
cubic/cubic & 250 & Hom./uniform & 2 & 0.074 & 0.000 & 0.653 & 0.132 & 40 \\
cubic/cubic & 500 & Het./concentrated & 1 & 0.064 & 0.000 & 0.981 & 0.158 & 10 \\
cubic/cubic & 500 & Het./uniform & 1 & 0.047 & 0.000 & 0.838 & 0.134 & 22 \\
cubic/cubic & 500 & Hom./concentrated & 1 & 0.038 & 0.000 & 0.944 & 0.155 & 45 \\
cubic/cubic & 500 & Hom./uniform & 1 & 0.026 & 0.000 & 0.603 & 0.130 & 32 \\
spiky/linear & 1000 & Het./concentrated & 1 & 0.034 & 0.317 & 0.978 & 0.089 & 12 \\
spiky/linear & 1000 & Het./uniform & 1 & 0.026 & 0.252 & 0.903 & 0.105 & 35 \\
spiky/linear & 1000 & Hom./concentrated & 1 & 0.025 & 0.317 & 0.958 & 0.104 & 38 \\
spiky/linear & 1000 & Hom./uniform & 1 & 0.016 & 0.252 & 0.853 & 0.105 & 42 \\
spiky/linear & 250 & Het./concentrated & 1 & 0.068 & 0.317 & 0.975 & 0.092 & 18 \\
spiky/linear & 250 & Het./uniform & 1 & 0.053 & 0.252 & 0.855 & 0.118 & 20 \\
spiky/linear & 250 & Hom./concentrated & 1 & 0.051 & 0.317 & 0.968 & 0.096 & 25 \\
spiky/linear & 250 & Hom./uniform & 1 & 0.033 & 0.252 & 0.806 & 0.114 & 40 \\
spiky/spline & 1000 & Het./concentrated & 1 & 0.087 & 0.142 & 0.903 & 0.176 & 10 \\
spiky/spline & 1000 & Het./uniform & 1 & 0.055 & 0.133 & 0.815 & 0.142 & 38 \\
spiky/spline & 1000 & Hom./concentrated & 1 & 0.050 & 0.142 & 0.822 & 0.170 & 42 \\
spiky/spline & 1000 & Hom./uniform & 1 & 0.034 & 0.133 & 0.618 & 0.141 & 32 \\
spiky/spline & 250 & Het./concentrated & 1 & 0.180 & 0.144 & 0.817 & 0.294 & 8 \\
spiky/spline & 250 & Het./uniform & 1 & 0.110 & 0.134 & 0.747 & 0.183 & 20 \\
spiky/spline & 250 & Hom./concentrated & 1 & 0.105 & 0.144 & 0.712 & 0.276 & 40 \\
spiky/spline & 250 & Hom./uniform & 1 & 0.068 & 0.134 & 0.532 & 0.173 & 32 \\
\bottomrule
\end{tabular}
\end{adjustbox}
\end{table*}

\begin{table*}[t]
\centering\small
\caption{Same-study interval chain for the cubic learner: means over 40 paired fits, at $n=125$ and $1000$. Coverage is integrated against the native design. The full paired contrasts and map controls are archived.}
\label{tab:chain}
\begin{tabular}{lrrrrrr}
\toprule
Regime & $\bar a_B$ & $c$ & $\hat q_c$ & $\overline{\hat q_ct_B}$ & Length & Coverage \\
\midrule
het / concentrated & 0.124$\to$0.043 & 0.201$\to$0.188 & 2.824$\to$7.974 & 0.153$\to$0.156 & 0.706$\to$0.688 & 0.903$\to$0.905 \\
het / uniform & 0.093$\to$0.033 & 0.732$\to$0.661 & 2.215$\to$7.919 & 0.206$\to$0.256 & 1.876$\to$1.834 & 0.907$\to$0.905 \\
hom / concentrated & 0.078$\to$0.026 & 0.482$\to$0.475 & 0.796$\to$2.514 & 0.036$\to$0.039 & 1.036$\to$1.029 & 0.907$\to$0.908 \\
hom / uniform & 0.051$\to$0.018 & 0.413$\to$0.439 & 2.240$\to$4.099 & 0.108$\to$0.074 & 1.042$\to$1.026 & 0.907$\to$0.908 \\
\bottomrule
\end{tabular}
\end{table*}
\begin{figure*}[t]
\centering
\includegraphics[width=\textwidth]{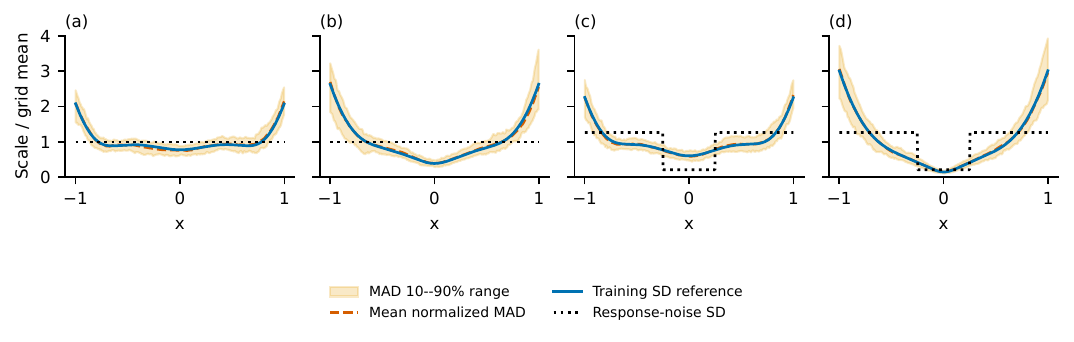}
\caption{Response noise and training sensitivity in the cubic learner at $n=250$: (a) homoscedastic/uniform, (b) homoscedastic/concentrated, (c) heteroscedastic/uniform, (d) heteroscedastic/concentrated. Each scale is divided by its uniform-grid mean to compare spatial shape. Shading is the pointwise 10--90\% range across 40 normalized raw MAD maps, not a confidence band. Response noise and training sensitivity can vary together, but have different spatial profiles.}
\label{fig:profiles}
\end{figure*}
\begin{figure*}[t]
\centering
\includegraphics[width=\textwidth]{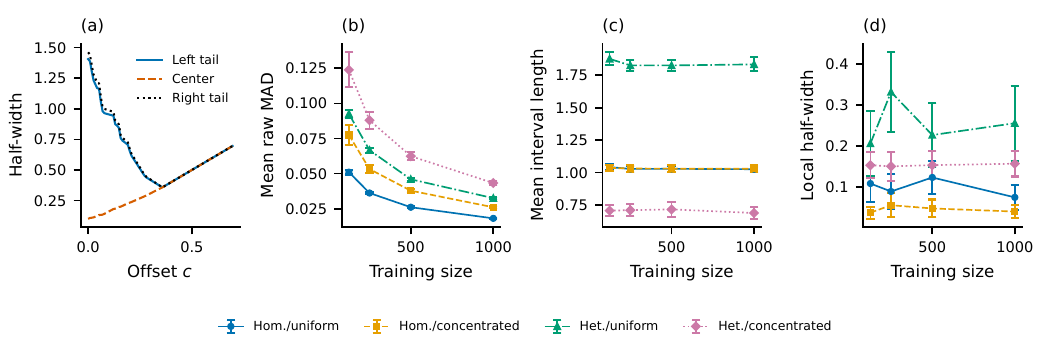}
\caption{BLCP separates a training-sensitivity map from its calibrated use. (a) For the cubic learner with heteroscedastic concentrated sampling ($n=250$, repetition zero), a predetermined offset path expands the central interval and contracts tail intervals until all half-widths equal $c$. (b--d) Across the four cubic regimes, larger training samples reduce mean raw MAD while calibrated interval lengths remain comparatively stable; (d) shows the local half-width component. Points average 40 training repetitions; bars are pointwise 95\% Student-$t$ intervals for these means, not paired contrasts or simultaneous bands. Lengths integrate over each native design; raw maps average over the common uniform grid.}
\label{fig:offset-chain}
\end{figure*}
Figures~\ref{fig:profiles} and~\ref{fig:offset-chain} distinguish source shape from calibrated width. For $n=1000$ minus $125$, paired mean-length changes are $-.016$ $[-.037,.004]$, $-.007$ $[-.024,.010]$, $-.043$ $[-.090,.005]$, and $-.018$ $[-.050,.015]$ in homoscedastic uniform/concentrated and heteroscedastic uniform/concentrated regimes, respectively. Their raw-MAD decreases have intervals excluding zero. Thus these comparisons resolve contraction of the estimated source without resolving a decrease in calibrated length.

\subsubsection{Equal-variance response laws}
\label{app:shape-protocol}

The four response laws are $Z\sim N(0,1)$, standardized Laplace with scale $1/\sqrt2$, $Z=E-1$ for unit exponential $E$, and a spatially varying law using Gaussian noise centrally and standardized Laplace noise in the tails. All have conditional mean zero and variance one, before multiplication by the same $\eta(x)$. Their higher moments differ: Laplace has heavier tails than Gaussian; centered exponential is skewed; the spatially varying law changes the relative response-quantile shape. The signal, cubic ridge learner, concentrated design and $n=1000$ match the focus. Forty fresh paired repetitions use $B=50$, independent tuning folds of 100 each, final calibration 200 and held-out response evaluation 200, with the same grid and analytic conditional-coverage diagnostics. Shared uniform streams are transformed by each inverse CDF, while training designs and bootstrap indices are identical across laws. Different repetition indices are independent; reference-design samples are disjoint.

All models are refitted under each law. The reference training-SD is computed from 1,024 design samples and the analytic linear-smoother moments; the identical reference arrays across laws verify the exact variance invariance. Finite-sample MADs are evaluated against that common target. Same-center MAD, reference, response-SD and five-fold learned residual scales use the same floor, tuning candidates and gated/length-only/zero rules. Conditional coverage and expected interval score use each law's own CDF and integrated tail. Independent SciPy CDF evaluations reproduce all saved coverages and local errors within $1.3\times10^{-15}$; numerical integration checks the expected tail-loss formula. The general envelope is also evaluated for every MAD and reference map, with independent root checks under all four response laws.

\begin{table*}[t]
\centering
\caption{Complete shape intervention with matched centers and four scales, 40 paired fits per law. $J_*,J_L,J_A$ are family-best, length-selected and actual gated local absolute coverage errors (percentage points). All and Tail are actual coverage (percent); IS is interval score. Last column retains the zero-offset error. Every length-only result, interval endpoint and per-fit statistic is retained in the reproduction data.}
\label{tab:shape-full}
\small
\begin{tabular}{lrrrrrrr}
\toprule
Map & $J_*$ & $J_L$ & $J_A$ & All & Tail & IS & $J_{c=0}$ \\
\midrule
\multicolumn{8}{l}{Gaussian} \\
MAD & 9.07 & 12.69 & 11.88 & 89.7 & 61.7 & 1.211 & 9.96 \\
Reference & 8.92 & 12.50 & 11.72 & 89.5 & 61.2 & 1.204 & 9.62 \\
$\eta$ & 0.19 & 10.33 & 8.91 & 89.7 & 67.5 & 1.052 & 2.06 \\
Residual & 5.50 & 11.44 & 10.77 & 89.8 & 63.1 & 1.172 & 6.04 \\
\multicolumn{8}{l}{Laplace} \\
MAD & 6.97 & 10.27 & 10.53 & 89.9 & 65.0 & 1.263 & 7.79 \\
Reference & 6.74 & 10.07 & 10.46 & 90.0 & 64.7 & 1.262 & 7.60 \\
$\eta$ & 0.10 & 8.00 & 7.45 & 89.7 & 71.5 & 1.136 & 2.15 \\
Residual & 4.18 & 9.24 & 9.38 & 89.9 & 66.6 & 1.226 & 4.81 \\
\multicolumn{8}{l}{Exponential} \\
MAD & 6.71 & 9.06 & 10.54 & 90.2 & 65.2 & 1.186 & 7.17 \\
Reference & 6.44 & 8.98 & 10.22 & 90.4 & 66.5 & 1.177 & 6.84 \\
$\eta$ & 0.71 & 2.29 & 6.35 & 90.0 & 75.0 & 1.034 & 1.86 \\
Residual & 4.40 & 6.95 & 9.57 & 90.1 & 66.8 & 1.148 & 4.77 \\
\multicolumn{8}{l}{TailLaplace} \\
MAD & 8.03 & 12.18 & 12.12 & 89.9 & 60.3 & 1.270 & 9.27 \\
Reference & 7.78 & 12.00 & 11.68 & 89.7 & 61.3 & 1.246 & 8.95 \\
$\eta$ & 0.16 & 10.45 & 9.26 & 89.6 & 66.2 & 1.147 & 2.20 \\
Residual & 5.21 & 11.33 & 11.06 & 89.9 & 62.3 & 1.229 & 5.75 \\
\bottomrule
\end{tabular}
\end{table*}

These comparisons isolate response shape at the same analytic training-variance target; they do not assert identical finite-sample bootstrap maps. After this prespecified experiment, an additional response-only diagnostic freezes each Gaussian fitted center and map while changing only the known response CDF in the population oracle. It uses no new samples or finite-sample tuning, and is labeled exploratory. Mean MAD family minima are 9.07, 6.92, 6.76 and 7.95 points for Gaussian, Laplace, centered exponential and tail Laplace, respectively; each optimum has a numerical bracket at most .05 points wide. The corresponding reference-map values are 8.92, 6.74, 6.44 and 7.78. Thus response-law effects persist with realized centers and maps fixed; all four laws are retained.

\begin{table}[H]
\centering
\caption{Variance-preserving shape intervention: 40 paired fits per law. All four laws have the same conditional means, variances and analytic reference training-SD map. MAD rank correlation $\rho$ targets that common reference. $J$ bound and affine $J_*$ use exact .9 population calibration (percentage points); Tail is actual gated coverage (percent). Tail Laplace changes only the tail response shape.}
\label{tab:shape-source}
\small
\begin{tabular}{lrrrr}
\toprule
Noise law & $\rho$ & $J$ bound & $J_*$ & Tail \\
\midrule
Gaussian & 0.984 & 3.98 & 9.07 & 61.7 \\
Laplace & 0.981 & 3.15 & 6.97 & 65.0 \\
Centered exp. & 0.983 & 2.67 & 6.71 & 65.2 \\
Tail Laplace & 0.981 & 3.24 & 8.03 & 60.3 \\
\bottomrule
\end{tabular}
\end{table}

The paired changes in affine family error from Gaussian responses are $-2.10$ $[-2.24,-1.96]$, $-2.36$ $[-2.59,-2.14]$, and $-1.04$ $[-1.18,-.90]$ percentage points for Laplace, centered exponential and spatially varying shape. Here $J_*$ is the affine minimum of $J$ at exact .9 marginal coverage; Appendix~\ref{app:population} defines the objective and selection contrasts. Conditional-variance preservation follows from Eq.~\eqref{eq:linear}, not equality of finite-sample prediction distributions.
\subsection{Width representation and numerical validation}
\label{app:compatibility-protocol}

The compatibility protocol was fixed before computing its results. It reuses all 40 focal centers/maps at $\beta=0,1,2,\infty$, all four response-shape cells (40 repetitions each) at $\beta=1$, and all eight neural cells (20 repetitions each) at $\beta=1$, with four matched maps throughout: 1,920 oracle rows. No additional model training is needed for these known-DGP diagnostics. Source estimates, floors, centers and independent reference designs remain those of the archived experiments. A separate affine search covers all 160 focal center/map pairs. CUDA float64 calculations use the existing software environment; CPU SciPy inversion and linear programming provide independent checks.

For each trial coverage, conditional-response quantiles are inverted with 40 bisection steps; 32 outer steps locate the marginal-feasibility crossing. Maximum marginal quadrature error in the validation set is $1.17\times10^{-10}$, maximum inverse-CDF discrepancy $1.47\times10^{-11}$, and 32 CPU frontier roots differ by less than $1.00\times10^{-10}$. Sixteen independent linear programs return the identical least width vector to reported precision. Analytic two-group comparisons cover 108 cases, including concordant and reversed map ordering and constant-width transforms; maximum difference is $1.19\times10^{-10}$. Increasing a computed optimum by $10^{-4}$ makes every checked envelope's marginal coverage exceed .9. These are finite-grid implementation checks, not a validation of conditional coverage for an unknown response law.

The 800/1,600-point check reevaluates the stored cubic coefficients, bootstrap MAD, residual-scale regression and independent reference moments. It does not interpolate the original arrays or add training repetitions. For $\mathcal G_1$, mean changes from 400 to 1,600 points are $-.157$, $-.126$, $-.017$ and $-.094$ percentage points for MAD, reference, noise SD and residual scale; maximum absolute individual changes are .453, .130, .080 and .462. For arbitrary monotone transforms the mean changes are $-.036$, $-.002$, $-.010$ and $-.762$ points. The residual-map maximum change is 28.309 points in one repetition. Such discrete-order sensitivity prevents treating the grid's monotone optimum as a certified continuous-support value; it is retained in the full results rather than excluded. The primary MAD/reference comparison is much more stable, but remains a quadrature calculation.

The residual outlier is repetition 7. Reconstructing its original-grid map agrees with the saved map to $8.9\times10^{-16}$, excluding a changed fit as the cause. On the coarse grid, its smallest residual scale occurs centrally ($x=.0225$); refinement reveals a lower tail value at $x=-.999375$. A monotone width must then cover this high-noise extreme before assigning widths to higher-map central locations. This illustrates why an ordering-based worst-location criterion is sensitive to boundary resolution, even when a fitted map changes smoothly.

All intervals for repetition means and paired differences use the Student-$t$ critical value and the sample SD across independent evaluation repetitions. These are unadjusted descriptive 95\% intervals, not simultaneous tests over all maps and settings. Reference maps are held fixed; resampling evaluation repetitions does not recover reference-estimation uncertainty. Recomputing the reference from disjoint 512-design halves gives mean $\mathcal G_1$ limits of 58.394\% and 58.388\%, and both monotone limits round to 89.890\%. This supports local reference stability but is not a full reference-error confidence interval. Table~\ref{tab:compatibility-all} reports all nonfocal settings, while the focal paired contrasts and complete machine-readable witnesses are retained with the reproducible analysis.
\begin{table*}[t]\centering\small
\caption{All nonfocal $\mathcal G_1$ minimum-coverage optima (percent), with 95\% intervals for repetition means. Shape cells have 40 repetitions and neural cells 20. E/H denotes heteroscedastic/homoscedastic noise and C/U concentrated/uniform sampling. Reference uncertainty and quadrature error are excluded from these statistical intervals.}
\label{tab:compatibility-all}
\begin{tabular}{lcccc}\toprule
Setting & MAD & Reference & Noise SD & Residual\\\midrule
NN 1000 E/C & 66.78 [64.94, 68.63] & 76.84 [76.52, 77.16] & 86.10 [85.16, 87.04] & 49.95 [49.24, 50.67] \\
NN 1000 E/U & 86.12 [85.96, 86.29] & 86.40 [86.26, 86.54] & 88.52 [88.22, 88.82] & 86.17 [86.03, 86.30] \\
NN 1000 H/C & 89.48 [89.36, 89.60] & 89.62 [89.52, 89.71] & 85.73 [84.66, 86.80] & 87.09 [86.24, 87.95] \\
NN 1000 H/U & 89.27 [89.15, 89.39] & 89.40 [89.29, 89.52] & 88.59 [88.26, 88.91] & 89.22 [89.13, 89.31] \\
NN 250 E/C & 68.86 [64.34, 73.38] & 74.26 [73.78, 74.73] & 76.47 [72.68, 80.27] & 46.46 [44.92, 48.00] \\
NN 250 E/U & 84.96 [84.43, 85.50] & 85.12 [84.57, 85.66] & 85.99 [85.15, 86.84] & 84.83 [84.34, 85.32] \\
NN 250 H/C & 88.09 [87.10, 89.07] & 88.97 [88.71, 89.23] & 75.47 [70.96, 79.97] & 83.14 [81.27, 85.00] \\
NN 250 H/U & 87.60 [87.03, 88.17] & 87.97 [87.33, 88.61] & 86.00 [85.13, 86.88] & 87.09 [86.29, 87.90] \\
Shape: Exponential & 58.33 [57.30, 59.36] & 59.07 [58.50, 59.64] & 86.93 [85.96, 87.90] & 52.19 [51.54, 52.83] \\
Shape: Gaussian & 57.29 [56.27, 58.32] & 58.41 [58.38, 58.45] & 88.58 [88.19, 88.97] & 50.44 [50.00, 50.89] \\
Shape: Laplace & 63.95 [62.98, 64.93] & 65.12 [65.09, 65.16] & 89.12 [88.87, 89.37] & 57.41 [56.64, 58.18] \\
Shape: TailLaplace & 62.42 [61.31, 63.53] & 63.92 [63.89, 63.96] & 89.13 [88.89, 89.38] & 53.24 [52.52, 53.96] \\
\bottomrule\end{tabular}\end{table*}

\paragraph{A complementary local-error bound.}
Proposition~\ref{prop:envelope} uses the same realized centers and full maps. Table~\ref{tab:source-bound} compares its lower bound on $J$ with the affine minimum and reports mean tail bounds. The MAD bound of 3.81 points is about 42\% of the affine upper estimate 9.07; the pointwise envelopes need not be jointly attainable, and $\mathcal G_1$ is larger than the affine family. Its exact-.9 tail bound of 83.6\% therefore does not predict the actual finite-calibration tail coverage of 62.7\% at a different marginal level.
\begin{table}[t]
\centering
\caption{Continuous source envelope in the focal setting, retaining realized center errors. Means over 40 fits on the 400-point quadrature. $J$ is in percentage points; tail coverage is in percent. The bound covers the larger class $\mathcal G_1$; the affine oracle is its BLCP subclass. The upper tail bound and achieved tail coverage refer to exact .9 population calibration, not the finite-calibration intervals.}
\label{tab:source-bound}
\small
\begin{tabular}{lrrrr}
\toprule
Map & $J$ bound & $J_*$ & Tail bound & Tail at $J_*$ \\
\midrule
MAD & 3.81 & 9.07 & 83.6 & 73.0 \\
Reference & 3.88 & 8.91 & 83.4 & 72.8 \\
$\eta$ & 0.04 & 0.20 & 90.1 & 89.9 \\
Residual & 3.30 & 5.60 & 84.5 & 79.7 \\
\bottomrule
\end{tabular}
\end{table}

\FloatBarrier

\subsection{Selection objectives and finite calibration}
\label{app:population}
\label{app:source-experiments}
\label{app:allocation-experiments}
For each realized center and stabilized map, the population analysis compares minimum local error with minimum average length at the same .9 marginal coverage. It covers the focal cell, six fresh cubic cells and eight neural cells, with MAD, independent training SD, response SD and residual scales. These DGP-dependent oracles are diagnostics rather than tuning inputs. \begin{table*}[t]
\centering\footnotesize\setlength{\tabcolsep}{3pt}
\caption{Offset direction in all six cubic confirmation settings, 40 paired repetitions per row, MAD map. $J_0$, $J_*$ and $J_A^{\rm pop}$ are population-recalibrated errors at zero, the family optimum and the projected selected offset (percentages). Actual differences compare gated versus $c=0$; brackets are paired 95\% intervals. The initial derivative has units of error per response unit. A negative initial derivative does not guarantee that the selected offset improves coverage.}
\label{tab:direction}
\begin{tabular}{lrrrrlll}\toprule
Regime & $J'(0+)$ & $J_0$ & $J_*$ & $J_A^{\rm pop}$ & $\Delta J$ (pp) & $\Delta$ IS & $\Delta$ length\\\midrule
Het./concentrated & -0.120 & 9.43 & 8.99 & 12.49 & 2.598 [1.845,3.351] & 0.149 [0.097,0.200] & -0.106 [-0.168,-0.044] \\
Het./uniform & -0.027 & 7.98 & 5.00 & 5.78 & -2.798 [-3.438,-2.158] & -0.030 [-0.060,-0.001] & 0.068 [0.006,0.130] \\
Hom./concentrated & -0.075 & 6.07 & 0.05 & 0.89 & -3.670 [-4.208,-3.131] & -0.238 [-0.264,-0.212] & -0.166 [-0.202,-0.129] \\
Hom./uniform & -0.074 & 4.94 & 0.05 & 0.98 & -2.917 [-3.357,-2.477] & -0.100 [-0.117,-0.084] & -0.065 [-0.093,-0.037] \\
Reverse/concentrated & -0.026 & 5.61 & 4.00 & 4.21 & -1.741 [-2.230,-1.252] & -0.090 [-0.117,-0.064] & -0.018 [-0.074,0.039] \\
Reverse/uniform & 0.135 & 12.86 & 12.86 & 13.82 & 0.465 [0.096,0.834] & 0.090 [0.054,0.126] & 0.085 [0.034,0.135] \\
\bottomrule\end{tabular}\end{table*}

For a fixed center and scale map, write

\begin{equation}
\begin{aligned}
C_x(c,q)&=\Phi((f(x)+c+qh(x)-\mu(x))/\eta(x))\\
&\quad-\Phi((f(x)-c-qh(x)-\mu(x))/\eta(x)),\\
J(c,q)&=\E_X|C_X(c,q)-.9|.
\end{aligned}
\end{equation}
We compare the minimum-$J$ and minimum-length members subject to $\E C_X=.9$. All such members lie on $0\le c\le c_{\max}$, where $q(c)$ is the population-calibration root and $c_{\max}$ is the constant-width solution. These DGP-dependent oracles are diagnostics, never tuning inputs.

Let $J_*$ denote the family minimum, $J_L$ the error at its length optimum, and $J_A^{\rm pop}$ the error after projecting the actual selected offset to $[0,c_{\max}]$ and recalibrating in the population. Then
\begin{equation}
\begin{aligned}
J_A={}&J_*+(J_L-J_*)+(J_A^{\rm pop}-J_L)\\
&+(J_A-J_A^{\rm pop}).
\end{aligned}
\label{eq:diagnostic-sum}
\end{equation}
The first term measures family restriction and the second the length-objective contrast. The last two are signed selection and calibration/offset-overshoot contrasts; they can improve error and are not nonnegative causal shares.

\begin{table}[t]
\centering\footnotesize\setlength{\tabcolsep}{2.5pt}
\caption{Focal decomposition of local absolute coverage error, in percentage points. The family column brackets the numerical optimum on the 400-point DGP quadrature; Obj adds the length-objective contrast, Sel the signed selection contrast, and Cal the signed calibration/offset-overshoot remainder. The upper family estimate plus the three contrasts equals Actual, up to rounding. Means over 40 fits, gated rule.}
\label{tab:decomposition}
\begin{tabular}{lrrrrr}\toprule
Map & Family & Obj & Sel & Cal & Actual\\\midrule
MAD & [9.02,9.07] & 3.70 & -0.40 & -0.33 & 12.04 \\
Reference & [8.87,8.91] & 3.59 & -0.18 & -0.41 & 11.91 \\
$\eta$ & [0.16,0.20] & 10.13 & 0.05 & -0.34 & 10.04 \\
Residual & [5.55,5.60] & 5.87 & -0.19 & -0.47 & 10.80 \\
\bottomrule\end{tabular}\end{table}

\begin{table}[t]
\centering
\caption{Focal uncertainty across 40 independent evaluation repetitions, in percentage points. Intervals are Student-$t$ intervals for means; the map contrast is paired. They condition on the saved independent reference and quadrature. The family estimate is the numerical upper bound, not an exactly known optimum. Numerical optimization brackets are reported separately.}
\label{tab:source-ci}
\small
\begin{tabular}{lrr}
\toprule
Statistic & Mean & 95\% interval \\
\midrule
MAD family upper & 9.07 & [8.83, 9.31] \\
MAD objective & 3.70 & [3.49, 3.90] \\
MAD actual & 12.04 & [11.35, 12.72] \\
MAD $-$ Reference family & 0.15 & [-0.08, 0.39] \\
\bottomrule
\end{tabular}
\end{table}

\paragraph{A bounded complete path.}
Under the Gaussian law and positive scales, $\E C_X(c,q)$ is strictly increasing in either nonnegative width parameter whenever the other is fixed. Let $c_{\max}$ solve $\E C_X(c_{\max},0)=.9$. No $c>c_{\max}$ can satisfy exact .9 coverage with $q\ge0$. For $c\in[0,c_{\max})$, a unique positive $q(c)$ solves the constraint, ending at $q(c_{\max})=0$. Thus a scalar search covers the full feasible family. Scales are divided by their native-weighted grid means for numerical conditioning; this leaves all interval families unchanged. Realized center error enters the Gaussian coverage formula without approximation.

\paragraph{Numerical bounds and quadrature.}
We begin with 129 offsets, including both endpoints. For an interval $[a,b]$, monotonicity gives $q(b)\le q(c)\le q(a)$. Consequently each half-width is bounded by $a+q(b)h(x)$ and $b+q(a)h(x)$. Let the corresponding local coverage bounds be $C_x^-,C_x^+$. Then
\begin{equation}
\begin{aligned}
\inf_{c\in[a,b]}J(c)&\ge\E\max\{C_X^--.9,.9-C_X^+,0\},\\
\inf_{c\in[a,b]}L(c)&\ge2\E\{a+q(b)h(X)\}.
\end{aligned}
\end{equation}
The best evaluated value is an upper bound; the minimum interval bound is a lower bound. We refine intervals that can improve either objective, up to 2,049 offsets per curve. Every completed curve reaches local-error gap at most $5\times10^{-4}$ and length gap at most $10^{-3}$; these are numerical bounds on the quadrature problem, subject to floating-point/root error. GPU double-precision roots have marginal residual below $10^{-8}$, with independent CPU checks. The focal 800/1,600-point repeats reevaluate polynomial bootstrap functions, analytic reference moments and the residual spline on the finer grid, rather than merely interpolating the previously selected objective values. They provide a resolution check, not an analytical continuous-integration certificate.

The family-optimal local coverage error is not necessarily a tail-coverage optimum. We retain central/tail coverage, length and interval score at both oracles in the result archive. Conditional optimality here uses an exact nominal marginal equality; this permits fair separation of spatial allocation from overall conservativeness, but differs from optimizing finite-sample conformal procedures over repeated calibration samples.

\paragraph{Signed selection contrasts.}
The actual offset may exceed $c_{\max}$, in which case no nonnegative multiplier $q$ can restore exact .9 coverage. We project only for the diagnostic path, recording this event; the deployed interval is unchanged. In the focal MAD cell this occurs in 12.5\% of repetitions. Equation~\eqref{eq:diagnostic-sum} is an exact telescoping identity using numerical family solutions: $J_*$ is a representation floor, $J_L-J_*$ is an objective contrast, and the remaining contrasts are signed. Sampling can accidentally improve the chosen metric or change marginal coverage, so reporting all contrasts as positive attributable losses would be incorrect. We do not use these oracle diagnostics to select a new deployed rule.

\paragraph{Numerical uncertainty in the length objective.}

\begin{table}[t]
\centering
\caption{Coverage-error ranges over all potentially $\epsilon$-optimal length solutions. $\epsilon$ is in response units; all $J$ quantities are percentage points. Mean range averages per-fit enclosing endpoints; max span is the largest per-fit enclosure. $\Delta J_L$ compares refined and original selected length minima. These are numerical set enclosures, not statistical confidence intervals.}
\label{tab:length-certification}
\small
\setlength{\tabcolsep}{4pt}
\begin{tabular}{llrrr}
\toprule
Map & $\epsilon$ & Mean $J$ range & Max span & Max $|\Delta J_L|$ \\
\midrule
MAD & 1e-03 & [12.20, 13.30] & 1.29 & 0.009 \\
MAD & 1e-05 & [12.59, 12.94] & 0.42 & 0.009 \\
Reference & 1e-03 & [11.90, 13.09] & 1.22 & 0.009 \\
Reference & 1e-05 & [12.31, 12.69] & 0.39 & 0.009 \\
$\eta$ & 1e-03 & [9.30, 11.28] & 1.99 & 0.013 \\
$\eta$ & 1e-05 & [10.01, 10.64] & 0.64 & 0.013 \\
Residual & 1e-03 & [10.67, 12.22] & 1.64 & 0.011 \\
Residual & 1e-05 & [11.22, 11.71] & 0.52 & 0.011 \\
\bottomrule
\end{tabular}
\end{table}

We independently refine every sampled local length minimum with bounded scalar optimization, retaining both endpoints. We then enclose the entire offset path rather than assuming this refinement found a unique global minimizer. For an interval $[a,b]$, monotonicity of the population root gives
\[
a+q(b)h(x)\le w_c(x)\le b+q(a)h(x).
\]
Applying $H_x$ gives $C_{\rm lo},C_{\rm hi}$. Valid interval-wise bounds are
\begin{align*}
J_{\rm lo}&=\E\max\{C_{\rm lo}-t,t-C_{\rm hi},0\},\\
J_{\rm hi}&=\E\max\{|C_{\rm lo}-t|,|C_{\rm hi}-t|\},\\
L_{\rm lo}&=2\E[a+q(b)h(X)].
\end{align*}
If $L_{\rm best}$ is the shortest evaluated length, every true $\epsilon$-optimal solution must lie in an interval with $L_{\rm lo}\le L_{\rm best}+\epsilon$. We retain all such intervals and refine until each interval's $J$ bracket is at most .01 percentage points wide; the global length bracket is at most $10^{-6}$ response units. The union's minimum $J_{\rm lo}$ and maximum $J_{\rm hi}$ enclose all eligible errors. This union may also retain slightly suboptimal points, so it is a conservative enclosure, not an exact range. It accounts for disconnected candidates and does not assume curvature or a unique optimum. The maximum change in the selected $J_L$ across all 160 focal map/fit pairs is .0135 points; MAD's maximum is .0092. The broader ranges in Table~\ref{tab:length-certification} quantify genuine near-optimum ambiguity plus enclosure slack. These results validate stability of the reported contrast without deducing it from a length tolerance alone.

A numerical optimization bracket, a repetition confidence interval and a near-optimum range answer different questions; none substitutes for the others.

\subsubsection{Fresh paired confirmation}
Fresh confirmation uses 40 independent repetition indices in each of six cubic cells, $n=1000$, with the same point learner, $B=50$ and fold sizes as the archived study. Four cells reproduce the original regimes; two reverse the heteroscedastic SDs to .6 centrally and .1 in the tails. Reference, training, holdout and bootstrap seeds start at 1010000, 1020000, 1030000 and 1040000, respectively, disjoint from previous controlled-study streams; cells share common random numbers for paired interventions. Reference SD again combines analytic conditional variance and variance of conditional means over 1,024 independent designs. Paired 95\% intervals are Student-$t$ intervals over the 40 within-cell repetition differences, with no multiplicity correction. All controls, including less favorable cases, are retained below and in the per-repetition archive.

The fresh heteroscedastic concentrated cell gives MAD/reference rank correlation .982, overall coverage 90.0\% and tail coverage 60.9\%, reproducing the original deficit. Every matched scale and rule is retained in Tables~\ref{tab:fresh-hom}--\ref{tab:fresh-reverse}, including unfavorable comparisons.

The six fresh cubic settings distinguish useful shrinkage from excessive or misdirected shrinkage (Table~\ref{tab:direction}). Under homoscedastic concentrated sampling, the zero-offset MAD map overallocates width to high-sensitivity tails. Its population error is 6.07 points, versus .05 at the best offset. Actual gated selection reduces local error by 3.67 points relative to $c=0$, and interval score by .238. In the focal heteroscedastic concentrated regime, the initial derivative is also negative: a small offset can reduce error from 9.43 to 8.99 points. The selected offset, however, goes beyond this useful region, giving 12.49 points after population recalibration. Under reversed uniform noise, the initial derivative is positive and the family minimum occurs at zero; actual gated selection increases error by .47 points. Offsets therefore should be interpreted through the alignment between current coverage errors and their width transfer, not prescribed solely from homoscedasticity, density or a high map correlation.

\subsubsection{Offset paths and spatial controls}
\label{app:followup}
Saved final-calibration residuals evaluate 81 predetermined offsets for diagnosis only; the deployed offset remains independently selected. The activation identity holds at all 129,600 evaluated points, and finite differences at positive untied pivots agree with Eq.~\eqref{eq:path} within $3.9\times10^{-7}$.

For the symmetric design with CDF $F_X$, reflection and rotations $x\mapsto F_X^{-1}((F_X(x)+d)\bmod1)$, $d=.25,.5$, preserve the population distribution of map values. Saved bootstrap functions are evaluated directly at transformed locations, followed by the same floor and stabilizer; this avoids interpolation of shuffled values. The center and observations remain fixed. Each transformed map is evaluated with both the original and its own retuned offset, followed by separate final calibration. Reflection preserves smoothness; rotations can add a wrap discontinuity.

At fixed $c$, quarter- and half-rotations increase mean length by .205 and .348; with retuning the increases are .136 and .170. Reflection changes length by .004. Unadjusted cellwise paired intervals resolve increases in 7/40, 24/40 and 27/40 cells for reflection and the two rotations, with two half-rotation decreases. Retuning gives 2, 23 and 23 increases, again with two half-rotation decreases. Thus spatial placement matters in some settings, while an approximately symmetric map makes reflection a weak intervention; these controls do not establish uniform local-coverage improvement.
\begin{table}[H]
\centering\footnotesize\setlength{\tabcolsep}{2.5pt}
\caption{Homoscedastic fresh confirmation: cubic learner, $n=1000$, 40 new repetitions per design. All scales and rules are retained. All/Tail are coverage (\%); $J$ is mean absolute local coverage error (percentage points); IS is expected interval score. Ref. denotes independent training SD; len. is length-only selection. Full diagnostic columns are retained in the accompanying source data.}
\label{tab:fresh-hom}
\begin{tabular}{@{}lrrrrr@{}}\toprule
Scale, rule & Length & All & Tail & $J$ & IS\\\midrule
\multicolumn{6}{l}{Homoscedastic, uniform}\\\midrule
MAD, gate & 1.034 & 91.0 & 91.2 & 2.3 & 1.259 \\
MAD, len. & 1.010 & 90.1 & 90.5 & 2.4 & 1.261 \\
MAD, $c=0$ & 1.099 & 90.1 & 91.5 & 5.2 & 1.359 \\
Ref., gate & 1.036 & 91.1 & 91.4 & 2.3 & 1.256 \\
Ref., len. & 1.014 & 90.3 & 90.7 & 2.3 & 1.259 \\
Ref., $c=0$ & 1.067 & 90.0 & 91.7 & 3.9 & 1.327 \\
$\eta$, gate & 1.031 & 91.1 & 91.1 & 2.1 & 1.251 \\
$\eta$, len. & 0.987 & 89.8 & 89.8 & 1.7 & 1.246 \\
$\eta$, $c=0$ & 0.987 & 89.8 & 89.8 & 1.7 & 1.246 \\
Leverage, gate & 1.039 & 91.2 & 91.5 & 2.4 & 1.257 \\
Leverage, len. & 1.014 & 90.3 & 90.7 & 2.3 & 1.259 \\
Leverage, $c=0$ & 1.065 & 89.9 & 91.6 & 3.9 & 1.326 \\
Residual, gate & 1.034 & 91.2 & 91.2 & 2.3 & 1.254 \\
Residual, len. & 0.996 & 90.0 & 90.0 & 2.1 & 1.250 \\
Residual, $c=0$ & 1.014 & 90.1 & 90.1 & 3.3 & 1.268 \\
Constant, gate & 1.031 & 91.1 & 91.1 & 2.1 & 1.251 \\
Constant, len. & 0.987 & 89.8 & 89.8 & 1.7 & 1.246 \\
Constant, $c=0$ & 0.987 & 89.8 & 89.8 & 1.7 & 1.246 \\
\multicolumn{6}{l}{Homoscedastic, concentrated}\\\midrule
MAD, gate & 1.058 & 91.6 & 93.3 & 2.7 & 1.266 \\
MAD, len. & 1.028 & 90.6 & 93.4 & 2.6 & 1.266 \\
MAD, $c=0$ & 1.223 & 89.6 & 99.0 & 6.4 & 1.504 \\
Ref., gate & 1.058 & 91.7 & 93.1 & 2.4 & 1.262 \\
Ref., len. & 1.038 & 90.8 & 93.3 & 2.4 & 1.270 \\
Ref., $c=0$ & 1.230 & 90.1 & 99.3 & 5.6 & 1.491 \\
$\eta$, gate & 1.033 & 91.2 & 91.0 & 2.0 & 1.252 \\
$\eta$, len. & 0.990 & 89.9 & 89.7 & 1.6 & 1.246 \\
$\eta$, $c=0$ & 0.990 & 89.9 & 89.7 & 1.6 & 1.246 \\
Leverage, gate & 1.056 & 91.6 & 93.2 & 2.5 & 1.265 \\
Leverage, len. & 1.035 & 90.6 & 93.4 & 2.5 & 1.271 \\
Leverage, $c=0$ & 1.223 & 90.1 & 99.3 & 5.6 & 1.485 \\
Residual, gate & 1.050 & 91.6 & 91.3 & 2.6 & 1.258 \\
Residual, len. & 1.009 & 90.3 & 90.1 & 2.3 & 1.254 \\
Residual, $c=0$ & 1.008 & 89.9 & 89.5 & 3.0 & 1.266 \\
Constant, gate & 1.033 & 91.2 & 91.0 & 2.0 & 1.252 \\
Constant, len. & 0.990 & 89.9 & 89.7 & 1.6 & 1.246 \\
Constant, $c=0$ & 0.990 & 89.9 & 89.7 & 1.6 & 1.246 \\
\bottomrule\end{tabular}
\end{table}

\begin{table}[H]
\centering\footnotesize\setlength{\tabcolsep}{2.5pt}
\caption{Heteroscedastic fresh confirmation: cubic learner, $n=1000$, 40 new repetitions per design. All scales and rules are retained. All/Tail are coverage (\%); $J$ is mean absolute local coverage error (percentage points); IS is expected interval score. Ref. denotes independent training SD; len. is length-only selection. Full diagnostic columns are retained in the accompanying source data.}
\label{tab:fresh-het}
\begin{tabular}{@{}lrrrrr@{}}\toprule
Scale, rule & Length & All & Tail & $J$ & IS\\\midrule
\multicolumn{6}{l}{Heteroscedastic, uniform}\\\midrule
MAD, gate & 1.878 & 91.0 & 88.0 & 5.5 & 2.355 \\
MAD, len. & 1.786 & 89.9 & 86.5 & 6.7 & 2.336 \\
MAD, $c=0$ & 1.810 & 89.7 & 86.3 & 8.3 & 2.385 \\
Ref., gate & 1.873 & 91.0 & 88.0 & 5.4 & 2.346 \\
Ref., len. & 1.785 & 89.9 & 86.6 & 6.5 & 2.329 \\
Ref., $c=0$ & 1.772 & 89.7 & 86.2 & 8.2 & 2.346 \\
$\eta$, gate & 1.657 & 90.5 & 88.4 & 3.7 & 2.114 \\
$\eta$, len. & 1.498 & 89.5 & 87.2 & 4.0 & 2.010 \\
$\eta$, $c=0$ & 1.574 & 89.9 & 90.0 & 1.7 & 1.974 \\
Leverage, gate & 1.900 & 91.3 & 88.4 & 4.6 & 2.352 \\
Leverage, len. & 1.810 & 90.1 & 86.8 & 5.7 & 2.339 \\
Leverage, $c=0$ & 1.792 & 89.5 & 86.0 & 7.8 & 2.368 \\
Residual, gate & 1.678 & 90.3 & 87.5 & 5.7 & 2.185 \\
Residual, len. & 1.574 & 89.6 & 86.9 & 6.1 & 2.116 \\
Residual, $c=0$ & 1.666 & 90.1 & 89.6 & 6.0 & 2.105 \\
Constant, gate & 1.878 & 90.9 & 87.9 & 4.7 & 2.354 \\
Constant, len. & 1.788 & 89.6 & 86.1 & 5.5 & 2.344 \\
Constant, $c=0$ & 1.788 & 89.6 & 86.1 & 5.5 & 2.344 \\
\multicolumn{6}{l}{Heteroscedastic, concentrated}\\\midrule
MAD, gate & 0.669 & 90.0 & 60.9 & 12.0 & 1.235 \\
MAD, len. & 0.616 & 89.7 & 61.1 & 11.8 & 1.185 \\
MAD, $c=0$ & 0.775 & 90.1 & 80.0 & 9.5 & 1.086 \\
Ref., gate & 0.668 & 90.1 & 63.1 & 11.5 & 1.202 \\
Ref., len. & 0.619 & 89.8 & 62.7 & 11.5 & 1.164 \\
Ref., $c=0$ & 0.759 & 90.2 & 79.8 & 9.3 & 1.072 \\
$\eta$, gate & 0.634 & 90.1 & 66.9 & 9.4 & 1.094 \\
$\eta$, len. & 0.582 & 89.9 & 67.2 & 9.2 & 1.036 \\
$\eta$, $c=0$ & 0.660 & 89.7 & 89.8 & 1.6 & 0.834 \\
Leverage, gate & 0.706 & 90.2 & 59.4 & 12.5 & 1.286 \\
Leverage, len. & 0.610 & 89.9 & 58.0 & 12.7 & 1.217 \\
Leverage, $c=0$ & 0.597 & 89.8 & 61.0 & 11.5 & 1.161 \\
Residual, gate & 0.662 & 90.2 & 64.0 & 10.8 & 1.182 \\
Residual, len. & 0.596 & 89.8 & 65.0 & 10.1 & 1.105 \\
Residual, $c=0$ & 0.692 & 90.0 & 82.1 & 6.1 & 0.981 \\
Constant, gate & 0.899 & 90.5 & 53.3 & 15.2 & 1.572 \\
Constant, len. & 0.821 & 89.8 & 49.8 & 15.9 & 1.556 \\
Constant, $c=0$ & 0.821 & 89.8 & 49.8 & 15.9 & 1.556 \\
\bottomrule\end{tabular}
\end{table}

\begin{table}[H]
\centering\footnotesize\setlength{\tabcolsep}{2.5pt}
\caption{Reversed-noise fresh confirmation: cubic learner, $n=1000$, 40 new repetitions per design. All scales and rules are retained. All/Tail are coverage (\%); $J$ is mean absolute local coverage error (percentage points); IS is expected interval score. Ref. denotes independent training SD; len. is length-only selection. Full diagnostic columns are retained in the accompanying source data.}
\label{tab:fresh-reverse}
\begin{tabular}{@{}lrrrrr@{}}\toprule
Scale, rule & Length & All & Tail & $J$ & IS\\\midrule
\multicolumn{6}{l}{Reversed heteroscedastic, uniform}\\\midrule
MAD, gate & 0.960 & 91.1 & 99.2 & 12.9 & 1.505 \\
MAD, len. & 0.873 & 90.5 & 99.1 & 13.3 & 1.459 \\
MAD, $c=0$ & 0.876 & 90.6 & 98.5 & 12.4 & 1.414 \\
Ref., gate & 0.957 & 91.1 & 99.4 & 13.0 & 1.506 \\
Ref., len. & 0.866 & 90.6 & 99.4 & 13.4 & 1.451 \\
Ref., $c=0$ & 0.851 & 90.5 & 98.8 & 12.7 & 1.415 \\
$\eta$, gate & 0.726 & 90.7 & 95.8 & 8.2 & 1.128 \\
$\eta$, len. & 0.669 & 90.4 & 96.3 & 9.0 & 1.112 \\
$\eta$, $c=0$ & 0.745 & 89.8 & 89.7 & 1.8 & 0.937 \\
Leverage, gate & 1.233 & 92.1 & 100.0 & 12.9 & 1.740 \\
Leverage, len. & 1.212 & 91.6 & 100.0 & 13.4 & 1.758 \\
Leverage, $c=0$ & 1.345 & 90.8 & 100.0 & 14.2 & 1.955 \\
Residual, gate & 0.771 & 90.7 & 97.7 & 11.1 & 1.280 \\
Residual, len. & 0.700 & 90.7 & 97.5 & 10.9 & 1.204 \\
Residual, $c=0$ & 0.774 & 90.1 & 92.6 & 6.8 & 1.091 \\
Constant, gate & 1.137 & 91.3 & 100.0 & 13.7 & 1.707 \\
Constant, len. & 1.092 & 90.8 & 100.0 & 14.2 & 1.705 \\
Constant, $c=0$ & 1.092 & 90.8 & 100.0 & 14.2 & 1.705 \\
\multicolumn{6}{l}{Reversed heteroscedastic, concentrated}\\\midrule
MAD, gate & 1.931 & 91.0 & 100.0 & 4.1 & 2.399 \\
MAD, len. & 1.876 & 90.0 & 100.0 & 4.7 & 2.403 \\
MAD, $c=0$ & 1.949 & 89.9 & 100.0 & 5.9 & 2.490 \\
Ref., gate & 1.973 & 91.6 & 100.0 & 3.7 & 2.402 \\
Ref., len. & 1.896 & 90.4 & 100.0 & 4.3 & 2.398 \\
Ref., $c=0$ & 1.907 & 89.9 & 100.0 & 4.9 & 2.438 \\
$\eta$, gate & 1.748 & 90.8 & 96.3 & 3.0 & 2.184 \\
$\eta$, len. & 1.611 & 89.8 & 95.4 & 3.1 & 2.097 \\
$\eta$, $c=0$ & 1.661 & 89.9 & 88.8 & 1.8 & 2.078 \\
Leverage, gate & 2.018 & 92.1 & 100.0 & 3.5 & 2.416 \\
Leverage, len. & 1.968 & 91.1 & 100.0 & 3.9 & 2.424 \\
Leverage, $c=0$ & 2.432 & 90.1 & 100.0 & 5.8 & 2.958 \\
Residual, gate & 1.779 & 90.8 & 97.4 & 4.7 & 2.235 \\
Residual, len. & 1.682 & 90.0 & 96.9 & 4.9 & 2.182 \\
Residual, $c=0$ & 1.701 & 89.8 & 91.8 & 4.9 & 2.163 \\
Constant, gate & 1.926 & 91.1 & 100.0 & 3.8 & 2.383 \\
Constant, len. & 1.847 & 89.9 & 100.0 & 4.3 & 2.374 \\
Constant, $c=0$ & 1.847 & 89.9 & 100.0 & 4.3 & 2.374 \\
\bottomrule\end{tabular}
\end{table}

\FloatBarrier

\section{Sensitivity and Extensions}
\label{app:extensions}
This appendix supports Section~\ref{sec:extensions} by testing the noise boundary, a fixed-initialization neural learner, multivariate inputs and finite-bootstrap variability.

\subsection{Noise smoothness}
\label{app:smooth-noise}
\begin{table*}[t]
\centering\small
\caption{Noise-transition intervention: 40 paired finite training repetitions, $n=1000$, $B=50$. Oracle minimum coverage (percent) at exact 90\% marginal coverage on 1,600 points. Smooth .2/.4 use transition intervals $[.15,.35]$/$[.05,.45]$ in $|x|$. The first two oracle columns recompute the source map; the last holds each repetition's effective step map fixed. Gap intervals are paired, unadjusted 95\% Student-$t$ intervals, conditional on the estimated reference maps. These are oracle class comparisons, not improvements of a deployed procedure.}
\label{tab:smooth-noise}
\begin{tabular}{llrrrr}\toprule
Noise & Map & $\mathcal G_1$ & $\mathcal G_\infty$ & Gap [95\% CI] & Fixed-map $\mathcal G_1$\\\midrule
Step & MAD & 57.20 & 88.89 & 31.70 [30.80, 32.59] & 57.20 \\
Step & Reference & 58.29 & 89.89 & 31.60 [31.56, 31.65] & 58.29 \\
Smooth .2 & MAD & 64.51 & 87.55 & 23.04 [21.84, 24.25] & 65.15 \\
Smooth .2 & Reference & 66.97 & 89.92 & 22.95 [22.91, 22.99] & 67.98 \\
Smooth .4 & MAD & 71.33 & 86.17 & 14.84 [13.30, 16.39] & 73.00 \\
Smooth .4 & Reference & 76.39 & 89.95 & 13.56 [13.53, 13.59] & 78.43 \\
\bottomrule\end{tabular}
\end{table*}

The response remains conditionally Gaussian with mean $x^3+.5x^2$. All three settings use the original cubic ridge learner with sum-loss penalty .01, 1,000 training observations, 50 pairs-bootstrap refits, disjoint tuning folds of 100 observations each, 200 final-calibration observations and 200 held-out test observations. Across 40 evaluation repetitions, the design samples, Gaussian draws and bootstrap indices are paired across noise conditions. Independent reference maps integrate label randomness analytically over 1,024 training designs. All intervals use the original tuning candidates, scale floor and stabilizer. For fixed-map oracle controls, the entire positive denominator from the step condition is retained, including its floor. Centers and response laws come from the corresponding noise condition. The interval transforms use known DGP information only for diagnosis.

The original 400-point computation is repeated on 1,600 midpoint nodes by reevaluating fitted cubic functions and recomputing reference moments. The largest absolute change in a condition-wise mean oracle optimum is .24 percentage points; the largest single-run change is .54 points. Six independent dense-kernel CPU root calculations agree with GPU optima within $6.6\times10^{-11}$. CPU ridge solves agree with GPU coefficients within $2.6\times10^{-15}$. These checks certify the specified computations, not the continuous-support supremum. Confidence intervals condition on saved reference maps, and do not incorporate their full estimation uncertainty.

\begin{table*}[t]
\centering\footnotesize\setlength{\tabcolsep}{3pt}
\caption{Finite calibrated intervals under noise smoothing, evaluated on 1,600 points. Coverage columns are percentages; Min is the mean across repetitions of the within-repetition minimum. Tail intervals are unadjusted 95\% Student-$t$ intervals for means over 40 repetitions, conditional on the reference maps. Location is the observed range of $|x|$ attaining a minimum. Gate and zero denote the original coverage-gated tuning and fixed $c=0$.}
\label{tab:smooth-finite}
\begin{tabular}{lllrrrrl}\toprule
Noise & Map & Rule & Overall & Min & Tail [95\% CI] & Length & Location\\\midrule
Step & MAD & gated & 89.71 & 38.49 & 61.75 [58.78, 64.71] & 0.653 & [0.251, 0.999] \\
Step & MAD & zero & 89.06 & 40.38 & 77.97 [76.54, 79.40] & 0.744 & [0.251, 0.442] \\
Step & Reference & gated & 89.47 & 38.74 & 61.20 [58.09, 64.32] & 0.635 & [0.251, 0.251] \\
Step & Reference & zero & 89.39 & 43.06 & 78.73 [77.79, 79.67] & 0.737 & [0.251, 0.251] \\
Smooth .2 & MAD & gated & 89.88 & 49.80 & 67.57 [64.97, 70.16] & 0.779 & [0.307, 0.999] \\
Smooth .2 & MAD & zero & 89.59 & 53.91 & 82.49 [81.22, 83.76] & 0.836 & [0.023, 0.524] \\
Smooth .2 & Reference & gated & 90.09 & 51.73 & 68.98 [66.54, 71.43] & 0.779 & [0.329, 0.999] \\
Smooth .2 & Reference & zero & 89.47 & 57.90 & 82.69 [81.93, 83.44] & 0.815 & [0.329, 0.329] \\
Smooth .4 & MAD & gated & 90.17 & 58.25 & 73.15 [70.25, 76.04] & 0.897 & [0.301, 0.999] \\
Smooth .4 & MAD & zero & 89.73 & 64.25 & 86.67 [85.65, 87.69] & 0.945 & [0.124, 0.644] \\
Smooth .4 & Reference & gated & 90.13 & 60.64 & 72.81 [70.37, 75.26] & 0.895 & [0.378, 0.999] \\
Smooth .4 & Reference & zero & 89.73 & 71.53 & 87.54 [86.98, 88.11] & 0.936 & [0.374, 0.376] \\
\bottomrule\end{tabular}
\end{table*}

Worst locations are reported as ranges of absolute grid coordinates across repetitions, since a mean signed coordinate can conceal symmetric tail minima. With the reference map and $c=0$, the minima shift from $|x|=.250625$ at the step boundary to approximately .3294 and .375 as the transition broadens. For gated MAD, some repetitions attain their minima near an endpoint instead. Finite-reference intervals are evaluated using the same interpolated reference function used during calibration; oracle grid refinements recompute reference moments. The latter check changes the quadrature representation and is reported separately.

The restricted class has a bounded log-growth rate, so a steep increase in the required response radius imposes a demanding relative-scale constraint. Smoothing relaxes this constraint without making training dispersion equal to response noise. The remaining gaps and the fixed-map controls connect this intervention to the source-decomposition question: response prediction depends on the response law and on how the measured training source is used. These results establish sensitivity over the specified transition widths, not a universal monotonicity result for arbitrary smoothing or learning problems.

\subsection{Fixed-initialization neural learner}
\label{app:neural}
The signal is $\sin(\pi x)$, with the same four sampling/noise regimes and $n=250,1000$. Three hidden ReLU layers have width 32 and no dropout. The primary initialization seed is 810000. These settings were specified before their runs, following the linear analysis. We reuse the existing batched ensemble implementation, copy the same initial weights into every model, and train by 400 full-batch Adam steps with learning rate .001 and weight decay $10^{-6}$. The fixed training procedure defines the learner; no convergence to a global neural optimum is assumed. Each cell has 20 evaluation training samples, 30 bootstrap fits per sample, 256 disjoint noisy reference fits, and holdout folds of sizes 100/100/200/200. The map floor is .01 times training-response SD, the stabilizer is $10^{-8}$ times that SD, and the 41 candidate offsets range from zero to twice that SD. Training, reference, holdout and bootstrap streams are distinct; intervention cells use common random numbers.

The reference estimates SD for this fixed initialization. Two disjoint 128-fit halves have correlations .833--.975 and relative absolute scale differences 5.4--7.6\%. These are sensitivity diagnostics, not confidence bounds for the true reference. Three additional initializations, together with the primary initialization, are fitted on the same 20 datasets per cell. Mean within-dataset variance across these four seeds is between $8.1\times10^{-5}$ and $1.0\times10^{-3}$, whereas empirical between-dataset variance at the primary fixed seed ranges from .0010 to .0391. These estimate different conditional objects with limited repetitions and are not an exact additive variance decomposition. Initialization effects remain nonzero even though the main map/reference comparison fixes them.

\begin{table*}[t]
\centering\small
\caption{Fixed-initialization neural check, all eight cells. Correlation is averaged over 20 individual maps; brackets give their 10--90\% range. The scale ratio uses uniform-grid means. Reference disagreement is the relative $L^1$ difference between two 128-fit reference halves.}
\label{tab:neural}
\begin{tabular}{lrrrrrr}
\toprule
Regime / $n$ & Correlation & MAD / ref. & Ref. disagreement & $q=0$ & Length & Coverage \\
\midrule
het / concentrated / 1000 & 0.83 [0.78, 0.90] & 0.89 & 0.05 & 5\% & 0.671 & 90.9\% \\
het / uniform / 1000 & 0.75 [0.65, 0.83] & 0.97 & 0.06 & 30\% & 1.856 & 91.6\% \\
hom / concentrated / 1000 & 0.79 [0.69, 0.86] & 0.92 & 0.08 & 45\% & 1.034 & 90.9\% \\
hom / uniform / 1000 & 0.48 [0.23, 0.70] & 0.96 & 0.06 & 60\% & 1.052 & 91.3\% \\
het / concentrated / 250 & 0.80 [0.70, 0.90] & 0.89 & 0.07 & 10\% & 0.730 & 91.1\% \\
het / uniform / 250 & 0.73 [0.61, 0.82] & 0.91 & 0.06 & 15\% & 1.851 & 91.1\% \\
hom / concentrated / 250 & 0.74 [0.59, 0.85] & 0.90 & 0.07 & 35\% & 1.062 & 91.2\% \\
hom / uniform / 250 & 0.35 [0.13, 0.54] & 0.92 & 0.05 & 40\% & 1.090 & 91.7\% \\
\bottomrule
\end{tabular}
\end{table*}
\begin{table*}[p]
\centering\footnotesize\setlength{\tabcolsep}{4pt}
\caption{Complete cross-learner mechanism check, 20 fixed-initialization neural fits per setting. Family-optimal $J_*$, length-optimal $J_L$ and actual gated $J_A$ are percentages. All/Central/Tail are actual gated coverages. IS is expected interval score. The last two columns retain zero-offset comparisons. Numerical family brackets have width at most .05 percentage points; all three selection rules and the constant control are retained in the accompanying per-repetition results.}
\label{tab:neural-allocation}
\begin{tabular}{lrrrrrrrrr}\toprule
Map & $J_*$ & $J_L$ & $J_A$ & All & Central & Tail & IS & $J_{c=0}$ & IS$_{c=0}$\\\midrule
\multicolumn{10}{l}{$n=1000$, Het./concentrated}\\\midrule
MAD & 4.61 & 11.37 & 9.68 & 90.9 & 96.4 & 69.3 & 1.105 & 7.97 & 1.192 \\
Reference & 3.50 & 11.03 & 10.24 & 91.1 & 96.9 & 67.6 & 1.116 & 8.00 & 1.301 \\
$\eta$ & 0.43 & 10.39 & 9.29 & 90.9 & 96.3 & 69.1 & 1.088 & 1.79 & 0.842 \\
Residual & 5.63 & 11.52 & 10.95 & 91.1 & 97.4 & 65.7 & 1.210 & 6.15 & 0.988 \\
\multicolumn{10}{l}{$n=1000$, Het./uniform}\\\midrule
MAD & 5.00 & 7.52 & 5.50 & 91.6 & 99.6 & 88.9 & 2.298 & 7.41 & 2.252 \\
Reference & 4.55 & 5.58 & 4.78 & 91.3 & 98.7 & 88.9 & 2.209 & 4.88 & 2.091 \\
$\eta$ & 0.32 & 4.23 & 3.52 & 91.1 & 97.3 & 89.0 & 2.139 & 2.08 & 1.988 \\
Residual & 4.86 & 5.89 & 5.30 & 91.1 & 99.3 & 88.4 & 2.236 & 6.04 & 2.118 \\
\multicolumn{10}{l}{$n=1000$, Hom./concentrated}\\\midrule
MAD & 0.18 & 0.19 & 2.29 & 90.9 & 90.6 & 92.1 & 1.262 & 7.57 & 1.681 \\
Reference & 0.17 & 0.18 & 2.34 & 90.6 & 90.2 & 92.3 & 1.264 & 6.67 & 1.658 \\
$\eta$ & 0.26 & 0.26 & 2.06 & 90.6 & 90.8 & 90.1 & 1.256 & 1.86 & 1.253 \\
Residual & 0.24 & 0.25 & 2.16 & 90.9 & 91.0 & 90.6 & 1.258 & 3.05 & 1.272 \\
\multicolumn{10}{l}{$n=1000$, Hom./uniform}\\\midrule
MAD & 0.19 & 0.19 & 2.88 & 91.3 & 90.8 & 91.5 & 1.269 & 6.72 & 1.392 \\
Reference & 0.19 & 0.19 & 2.59 & 91.0 & 90.3 & 91.2 & 1.264 & 4.25 & 1.290 \\
$\eta$ & 0.20 & 0.20 & 2.73 & 90.8 & 90.9 & 90.8 & 1.264 & 2.05 & 1.254 \\
Residual & 0.19 & 0.19 & 2.55 & 90.8 & 90.9 & 90.8 & 1.263 & 3.33 & 1.273 \\
\multicolumn{10}{l}{$n=250$, Het./concentrated}\\\midrule
MAD & 5.32 & 11.71 & 10.11 & 91.1 & 96.7 & 68.5 & 1.195 & 9.07 & 1.338 \\
Reference & 3.87 & 11.22 & 8.61 & 90.6 & 95.1 & 72.5 & 1.095 & 7.90 & 1.255 \\
$\eta$ & 1.36 & 10.57 & 9.56 & 90.8 & 96.3 & 68.6 & 1.174 & 2.48 & 0.876 \\
Residual & 6.37 & 12.34 & 10.78 & 90.4 & 96.6 & 66.0 & 1.250 & 7.21 & 1.106 \\
\multicolumn{10}{l}{$n=250$, Het./uniform}\\\midrule
MAD & 5.00 & 7.45 & 6.05 & 91.1 & 99.0 & 88.5 & 2.322 & 7.50 & 2.298 \\
Reference & 4.76 & 5.78 & 4.99 & 91.4 & 98.7 & 88.9 & 2.208 & 5.07 & 2.136 \\
$\eta$ & 1.05 & 4.19 & 3.72 & 91.3 & 97.1 & 89.4 & 2.116 & 2.36 & 2.019 \\
Residual & 5.00 & 7.31 & 5.84 & 91.3 & 99.5 & 88.5 & 2.302 & 7.15 & 2.258 \\
\multicolumn{10}{l}{$n=250$, Hom./concentrated}\\\midrule
MAD & 0.66 & 0.69 & 2.71 & 91.2 & 91.2 & 91.4 & 1.284 & 7.51 & 1.645 \\
Reference & 0.63 & 0.67 & 2.89 & 91.2 & 90.8 & 92.6 & 1.291 & 6.50 & 1.576 \\
$\eta$ & 0.94 & 0.94 & 2.49 & 90.9 & 91.3 & 89.1 & 1.278 & 2.18 & 1.274 \\
Residual & 0.84 & 0.85 & 3.06 & 91.2 & 91.6 & 89.7 & 1.288 & 4.82 & 1.347 \\
\multicolumn{10}{l}{$n=250$, Hom./uniform}\\\midrule
MAD & 0.62 & 0.62 & 3.23 & 91.7 & 90.9 & 92.0 & 1.299 & 7.11 & 1.429 \\
Reference & 0.58 & 0.59 & 3.06 & 90.9 & 89.0 & 91.6 & 1.292 & 3.88 & 1.315 \\
$\eta$ & 0.65 & 0.65 & 2.34 & 91.3 & 91.5 & 91.2 & 1.277 & 1.74 & 1.269 \\
Residual & 0.64 & 0.64 & 2.68 & 90.8 & 91.2 & 90.7 & 1.282 & 6.16 & 1.375 \\
\bottomrule\end{tabular}\end{table*}

We complete the same source--family--objective--selection analysis for all eight fixed-initialization neural settings, using saved point/bootstrap fits and independent references. New five-fold neural training predictions supply a residual-scale control; all maps use the same folds, floor and offset candidates. At $n=1000$ under heteroscedastic concentrated sampling, MAD's family floor is 4.61 points and its length-objective contrast is 6.76 points; the actual error is 9.68 points. Gated MAD gives 90.9\% overall and 69.3\% tail coverage, while the reference map gives 91.1\% and 67.6\%. By contrast, the two homoscedastic neural family floors are below .2 points, and positive offsets reduce the excess spatial variation of zero-offset maps. Table~\ref{tab:neural-allocation} reports every setting and matched scale. This establishes the diagnostic chain in a second learning procedure, while retaining the one-dimensional Gaussian scope.

The residual-scale comparison uses five training-only out-of-fold neural fits per training sample, with the same spline log-residual regression and clipping as Appendix~\ref{app:protocol}; all scales retain the same held-out data and candidate offsets. Table~\ref{tab:compatibility-all} reports the corresponding $\mathcal G_1$ coverage limits. These population diagnostics use the realized neural center and known response law rather than assuming Gaussian fitted-prediction distributions.

\subsection{Multivariate inputs and finite bootstrap counts}
\label{app:multivariate}
All four multivariate cells were specified before their runs and are retained. It crosses input dimension $d\in\{5,20\}$ with uniform and concentrated designs. The former is uniform on $[-1,1]^d$; the latter mixes uniform laws on $[-.2,.2]^d$ and $[-1,1]^d$ with probabilities .8 and .2. Define
\[
\begin{aligned}
r(x)&=\sqrt{d^{-1}\sum_j x_j^2},\\
u(x)&=\min\{1,\max\{0,(r(x)-.25)/.35\}\},\\
\eta(x)&=.1+.5\{3u(x)^2-2u(x)^3\},\\
\mu(x)&=.5x_1+.5r(x)^2+.2x_1x_2.
\end{aligned}
\]
Responses are Gaussian. The mean lies in the fixed feature span $(1,x_1/\sqrt d,\ldots,x_d/\sqrt d,r(x)^2,x_1x_2)$. All coordinates affect the radius, noise and fitted predictor; level sets of the noise are curved. Sum-loss ridge uses penalty $.01I$ and deterministic GPU float64 fits.

Each cell has 20 independent training repetitions with $n=1000$, tuning folds of 100 observations each, and disjoint final-calibration and test sets of 200 each. The primary map uses $B=50$; shared bootstrap prefixes give $B=25,100,200$. Three further independent batches of 50 refits supply four conditional replicate maps at $B=50$. Each center and held-out sample is shared across MAD50, MAD200, independent-reference SD and noise SD, under gated and zero-offset rules. Floors, stabilizers, candidate offsets, finite conformal ranks and fallback rules match the main protocol.

An independent reference uses 1,024 training designs, averaging analytic conditional coefficient covariances and adding the sample covariance of conditional mean coefficients. Quadratic forms of this covariance give the reference training variance at each location; its square root is the reference SD. A split into two disjoint sets of 512 designs assesses reference variation. The reference is shared across the 20 evaluation repetitions in each cell.

We compute the fixed-map optima on 8,192 scrambled Sobol locations transformed to the native design distribution, with equal weights, and compare against the nested first 2,048 locations. All reported minima are over these sampled locations. This numerical diagnostic becomes sensitive to sparsely represented directions as dimension grows; the resolution analysis reports that sensitivity separately from variation across training repetitions. The same least-envelope solver is used in the one-dimensional and multivariate studies.

\begin{table*}[t]
\centering
\caption{All multivariate map controls, averaged over 20 repetitions. $p_1,p_\infty$ optimize minimum coverage under exact .90 integration-rule marginal coverage; the remaining columns evaluate the actual gated interval. Coverage and $J$ are percentages; outer means $r(x)>.4$. All maps share the center and data splits. These diagnostics include finite center error.}
\label{tab:multivariate-all}
\begin{tabular}{llrrrrrr}
\toprule
$d$, design & Map & $p_1$ & $p_\infty$ & Overall & Outer & $J$ & Length\\
\midrule
5, U & MAD50 & 85.25 & 85.26 & 91.28 & 90.40 & 4.65 & 1.880\\
5, U & MAD200 & 85.44 & 85.51 & 91.02 & 90.11 & 4.34 & 1.849\\
5, U & Reference & 86.56 & 88.00 & 90.98 & 90.07 & 4.43 & 1.851\\
5, U & NoiseSD & 88.12 & 88.96 & 90.94 & 90.43 & 3.01 & 1.793\\
5, C & MAD50 & 68.14 & 86.87 & 90.63 & 63.10 & 10.89 & 0.635\\
5, C & MAD200 & 76.51 & 87.36 & 90.40 & 65.16 & 10.28 & 0.602\\
5, C & Reference & 84.59 & 88.15 & 90.46 & 65.46 & 10.16 & 0.614\\
5, C & NoiseSD & 82.29 & 84.61 & 90.26 & 67.06 & 8.88 & 0.603\\
20, U & MAD50 & 84.35 & 84.42 & 91.56 & 91.54 & 3.05 & 2.015\\
20, U & MAD200 & 84.77 & 84.90 & 91.46 & 91.44 & 3.02 & 2.004\\
20, U & Reference & 85.81 & 86.94 & 91.79 & 91.78 & 2.81 & 2.021\\
20, U & NoiseSD & 85.18 & 86.88 & 91.30 & 91.29 & 2.10 & 1.980\\
20, C & MAD50 & 61.16 & 75.12 & 89.89 & 69.61 & 9.12 & 0.663\\
20, C & MAD200 & 67.95 & 76.36 & 90.33 & 71.35 & 8.57 & 0.665\\
20, C & Reference & 73.83 & 77.87 & 90.65 & 69.66 & 9.13 & 0.714\\
20, C & NoiseSD & 71.33 & 73.10 & 90.67 & 67.90 & 9.77 & 0.718\\
\bottomrule
\end{tabular}
\end{table*}

\begin{table*}[t]
\centering
\caption{Bootstrap and reference diagnostics. Rank correlations use nested prefixes. MC share (\%) is the estimated within-training fraction of raw-MAD variance at $B=50$, using four independent batches. Reference CV describes spatial contrast; half-difference is the mean relative difference (\%) between two 512-design references. These are variance and sensitivity summaries, not fractions of total estimation error.}
\label{tab:multivariate-mc}
\begin{tabular}{lrrrrrrr}
\toprule
$d$, design & $\rho_{25}$ & $\rho_{50}$ & $\rho_{100}$ & $\rho_{200}$ & MC share & Ref. CV & Half-diff.\\
\midrule
5, U & 0.666 & 0.797 & 0.875 & 0.923 & 90.7 & 0.244 & 0.146\\
5, C & 0.796 & 0.862 & 0.905 & 0.929 & 71.3 & 1.068 & 0.184\\
20, U & 0.378 & 0.506 & 0.634 & 0.741 & 92.3 & 0.109 & 0.114\\
20, C & 0.667 & 0.726 & 0.781 & 0.827 & 75.2 & 0.936 & 0.183\\
\bottomrule
\end{tabular}
\end{table*}

\begin{table*}[t]
\centering
\caption{Change in optimized minimum coverage (percentage points) when refining 2,048 to 8,192 Sobol locations. Mean changes are shown by map and class; the final column is the largest absolute change across repetitions and all four maps. Negative changes reflect additional restrictive locations as well as integration changes.}
\label{tab:multivariate-grid}
\begin{tabular}{lrrrrr}
\toprule
$d$, design & MAD $p_1$ & MAD $p_\infty$ & Ref. $p_1$ & Ref. $p_\infty$ & Max. abs.\\
\midrule
5, U & -0.14 & -0.15 & -0.06 & -0.12 & 3.20\\
5, C & -3.31 & -0.42 & -0.15 & -0.18 & 7.72\\
20, U & -0.66 & -0.66 & -0.47 & -0.53 & 2.11\\
20, C & -4.03 & -3.05 & -2.00 & -2.10 & 9.04\\
\bottomrule
\end{tabular}
\end{table*}

\paragraph{Finite-bootstrap variation.}
The four independent batches use Eq.~\eqref{eq:bootstrap-mc} with $K=4$, retaining negative estimates of the between-training component. Shared prefixes measure the effect of increasing $B$; disjoint batches estimate within-training Monte Carlo variability. Neither identifies bootstrap approximation bias or reference-estimation error.

\paragraph{Observed-response subgroup assessment.}
Before fitting, we define inner and outer groups by $r(x)\le.4$ and $r(x)>.4$. For each fitted interval, the independent test set supplies covered and total counts in each group. Clopper--Pearson intervals use error probability $.05/2$ per group, giving simultaneous coverage of at least 95\% for the two group probabilities conditional on the fitted interval. Empty groups receive $[0,1]$. The saved counts and intervals provide an observed-response diagnostic alongside the known-law coverage. This check concerns the interval selected in that repetition; the fixed-map oracle also examines alternative widths.

\paragraph{Statistical interpretation.}
The four primary MAD50 contrasts between $\mathcal G_\infty$ and $\mathcal G_1$ use Bonferroni-adjusted Student-$t$ intervals with family error probability .05 under the usual repeated-run approximation. Other intervals describe individual paired means without multiplicity correction. Earlier focal experiments, post-outcome controls, this new extension and numerical sensitivity analyses retain their separate roles.

\paragraph{Numerical and observed-response checks.}
Independent CPU coefficient fits agree within $9.2\times10^{-15}$, and saved oracle coverage agrees with the Gaussian CDF within $4.4\times10^{-16}$. The maximum marginal-budget residual is $1.0\times10^{-10}$. The outer-group MAD50 checks give $d=20$, concentrated: 30--51 outer observations and 13/20 upper endpoints below .90; $d=20$, uniform: 199--200 outer observations and 0/20 upper endpoints below .90; $d=5$, concentrated: 27--46 outer observations and 17/20 upper endpoints below .90; $d=5$, uniform: 172--188 outer observations and 3/20 upper endpoints below .90. The simultaneous confidence level applies to the two groups of each fitted interval; the counts across training repetitions are descriptive.

\FloatBarrier

\section{Benchmark Comparisons and Robustness}
\label{app:results}
The benchmarks support Section~\ref{sec:benchmarks}. They assess coverage, length and interval score, with uncertainty-source identification reserved for the controlled studies.

\subsection{Four-signal spline benchmark}
\label{app:tuning}
The separate four-signal benchmark uses the cubic and spiky signals above plus $\sin(\pi x)$ and $e^x-1.5$, a common ten-knot cubic spline, and the same four base noise/design regimes. Each of 20 repetitions per cell contains 500 observations split into 250 training, 37 inner-calibration, 38 tuning-evaluation, 100 final-calibration and 75 test points. Its main $B$ is 50, absolute floor $.03$, stabilizer $10^{-8}$, and candidate offsets $0,.05,\ldots,2$. References use 1,024 disjoint noisy training repetitions per cell, rather than the Rao--Blackwellized reference used in the primary interventions. These protocols are reported separately; their outcomes are not pooled as equivalent repetitions.

CQR uses the same spline basis with pinball fitting of the .05 and .95 quantiles, 1,000 Adam steps, learning rate .03 and coefficient penalty $10^{-6}$. Endpoints are sorted identically on calibration and test data, and negative conformal corrections are retained. UACQR-S uses uncertainty across 50 equally spaced fitting snapshots. They provide practical context, not isolated comparisons of uncertainty source. In all 16 clean settings, MAD mean intervals are longer than CQR; this does not establish a mechanism failure or a universal efficiency ordering. Local adaptation and coverage must be read jointly with width.

\begin{table*}[t]
\centering
\caption{Four-signal spline study: each regime aggregates four signals and 20 evaluations per signal. These maps include the fixed 0.03 floor. Mean-map and single-map correlations are distinct; $J$ is expressed as a fraction.}
\label{tab:prior}
\small
\begin{adjustbox}{max width=\linewidth}
\begin{tabular}{@{}lrrrr@{}}
\toprule
Regime & Mean-map $\rho$ & Single-map $\rho$ & $q=0$ (\%) & $J$ \\
\midrule
Hom./uniform & 0.884 & 0.459 & 51.2 & 0.046 \\
Hom./concentrated & 0.936 & 0.740 & 56.2 & 0.043 \\
Het./uniform & 0.971 & 0.761 & 31.2 & 0.061 \\
Het./concentrated & 0.940 & 0.813 & 17.5 & 0.097 \\
\bottomrule
\end{tabular}
\end{adjustbox}
\end{table*}

\begin{table}[t]
\centering
\caption{Same-center controls in the four-signal benchmark, equal weight over its 16 settings and 20 repetitions per setting. Coverage is integrated under each setting's native design. Oracle RMS uses the known DGP and realized fitting error; it is a diagnostic, not a conditional-quantile oracle. $J$ is expressed as a fraction.}
\label{tab:controls}
\small
\begin{adjustbox}{max width=\linewidth}
\begin{tabular}{@{}lrrrr@{}}
\toprule
Map/method & Length & Coverage (\%) & $J$ & $q=0$ (\%) \\
\midrule
Vanilla & 1.236 & 90.38 & 0.067 & 0.0 \\
MAD & 1.280 & 92.28 & 0.062 & 39.1 \\
SD & 1.275 & 92.16 & 0.063 & 38.1 \\
MAD\_c0 & 1.263 & 90.34 & 0.066 & 0.0 \\
Constant & 1.338 & 91.72 & 0.067 & 27.5 \\
Shuffled & 1.435 & 92.29 & 0.074 & 47.5 \\
Reference & 1.255 & 92.00 & 0.060 & 35.6 \\
Oracle\_RMS & 1.109 & 90.28 & 0.023 & 0.0 \\
\bottomrule
\end{tabular}
\end{adjustbox}
\end{table}

The Oracle\_RMS diagnostic uses $\{\eta^2(x)+(\mu(x)-\hat f(x))^2\}^{1/2}$. It includes the realized center error and should not be called a true conditional residual-quantile map. Its lower average local-coverage error shows that training dispersion alone need not supply all relevant spatial information. It does not identify an optimal interval family.

Aggregation stress replaces five of 50 saved bootstrap prediction functions with the original prediction plus $20\{.1+\max(x-.25,0)/.75\}$. This is a specified perturbation to predictions, not a training-data contamination experiment. Average MAD interval length changes from 1.280 to 1.277, while SD length changes from 1.275 to 1.416, with corresponding coverage changes. Matched zero-offset and floor-free versions are retained in the archived diagnostics. Clean-data SD and MAD comparisons do not establish a general practical advantage for robust aggregation.

\paragraph{Tuning and floor sensitivity.}
On the frozen four-signal predictions, we compare the original coverage-gated tuning rule with length-only tuning, retaining untouched final calibration. For the 38-point tuning-evaluation fold, the gate requires at least 35 covered observations, corresponding to 92.1\% empirical coverage. This discretization is an efficiency-selection issue; it does not invalidate independent final calibration. The primary rule never falls back in these 320 runs. Removing the gate changes inactivity from 39.1\% to 20.6\%, with integrated coverage changing from 92.28\% to 91.29\% and length from 1.280 to 1.192.

Thirty random repartitions of the same 75 tuning observations per fitted model give mean within-model SDs of the chosen offset of .218 (gated) and .171 (length-only). These repartitions are dependent diagnostics, not new training repetitions. Separate independently sampled tuning budgets of 75, 150 and 300 points yield inactive proportions 37.2\%, 23.4\%, 24.4\% for gated selection and 19.4\%, 11.6\%, 5.9\% for length-only selection. Larger budgets change the amount of information available and are not equal-budget performance comparisons. Results do not establish monotonic improvement of every rule or setting.

The four-signal benchmark floor is active at 19.5\% of native-weighted grid locations averaged across runs. Sensitivity analyses retain floors 0, .01, .03 and .1 for synthetic maps and corresponding training-scale fractions for real maps. Coverage paths recalibrate several nominal levels using frozen quantile endpoints; these are calibration-path diagnostics, not separately refitted CQR models at each level. Nested bootstrap counts 25, 50 and 100 are available in the four-signal experiment.

The tuning and repartitioning checks were designed after the original benchmark; they are exploratory and retain independent final calibration.

Mean-map rank correlation is .933 versus .693 for individual maps. MAD length is 1.280 at 92.28\% coverage, compared with 1.435 at 92.29\% for the shuffled-map control. Seven unadjusted cellwise paired intervals favor shorter MAD intervals and one favors longer intervals; the remaining comparisons do not resolve a direction. Averaging maps therefore should not replace reporting individual-map agreement.
\subsection{Real-data benchmark}
\label{app:real-data}

The supplementary data are Bike, Bio, Blog, Communities, two Facebook variants, three MEPS datasets and STAR. Six split seeds use 60/10/15/15\% training/tuning/calibration/test fractions; tuning is subdivided into disjoint halves. Training-only preprocessing includes scaling, filtering and missing-value handling. Predictors are three-hidden-layer ReLU networks of width 128, dropout .1, Adam learning rate $.001$, weight decay $10^{-6}$, minibatch size 256 and 50 fixed epochs. Fifty independently indexed and initialized bootstrap networks are fitted using batched GPU operations. The scale floor is $.05$ times training-response SD, $\varepsilon=10^{-8}$, and $c=0,.1,\ldots,2$ in the transformed response units.

CQR uses 19 quantiles and consistent rowwise rearrangement. UACQR-S/P use the 50 epoch snapshots following the epoch-based construction of \citet{rossellini2024uacqr}. These are specified implementations, not a reproduction of an extensive hyperparameter search. A five-fold training-only cross-fitted residual-normalization baseline is also archived; MAD is shorter in eight of ten datasets under that particular baseline. All final-calibration operations use float64 order statistics and the same score and interval stabilizer. Neural uncertainty includes optimizer variation.

All reported results follow the independent tuning, final-calibration and test protocol above. Dataset split repetitions share observations, so they are not six independent population studies. Every dataset is reported, including comparisons unfavorable to BLCP. The experiment archive retains protocol and implementation histories; historical calibration-set summaries are not used as test evidence.

\begin{table*}[t]
\centering
\caption{Independent-test mean interval length and coverage (percent in parentheses), six splits per dataset. Dataset repeats share observations; this is a supplementary practical check, not a source-identification experiment.}
\label{tab:real}
\small
\begin{adjustbox}{max width=\linewidth}
\begin{tabular}{@{}lrrrrrr@{}}
\toprule
Dataset & Vanilla & MAD & SD & CQR & UA-S & UA-P \\
\midrule
bike & \shortstack{0.805\\(90.1)} & \shortstack{0.742\\(91.2)} & \shortstack{0.732\\(91.2)} & \shortstack{0.687\\(90.7)} & \shortstack{0.661\\(90.4)} & \shortstack{0.761\\(90.7)} \\
bio & \shortstack{1.706\\(90.0)} & \shortstack{1.479\\(90.2)} & \shortstack{1.433\\(90.2)} & \shortstack{1.407\\(90.1)} & \shortstack{1.393\\(90.1)} & \shortstack{1.457\\(90.5)} \\
blog & \shortstack{3.720\\(90.2)} & \shortstack{3.080\\(90.2)} & \shortstack{5.580\\(90.2)} & \shortstack{2.182\\(90.1)} & \shortstack{2.343\\(90.2)} & \shortstack{2.197\\(90.3)} \\
com & \shortstack{2.180\\(91.3)} & \shortstack{1.755\\(91.1)} & \shortstack{1.832\\(91.3)} & \shortstack{1.646\\(90.6)} & \shortstack{1.634\\(89.2)} & \shortstack{1.631\\(89.6)} \\
fb1 & \shortstack{2.682\\(90.1)} & \shortstack{2.176\\(90.0)} & \shortstack{2.058\\(89.9)} & \shortstack{1.882\\(90.1)} & \shortstack{1.862\\(90.0)} & \shortstack{1.749\\(90.2)} \\
fb2 & \shortstack{2.520\\(89.8)} & \shortstack{2.248\\(90.0)} & \shortstack{2.280\\(90.0)} & \shortstack{1.964\\(90.0)} & \shortstack{1.891\\(90.1)} & \shortstack{1.731\\(90.2)} \\
meps19 & \shortstack{4.713\\(90.4)} & \shortstack{3.693\\(90.7)} & \shortstack{3.680\\(90.2)} & \shortstack{3.654\\(90.8)} & \shortstack{3.160\\(90.3)} & \shortstack{2.915\\(90.4)} \\
meps20 & \shortstack{4.536\\(90.3)} & \shortstack{3.653\\(90.6)} & \shortstack{3.705\\(90.6)} & \shortstack{3.635\\(90.6)} & \shortstack{3.257\\(90.8)} & \shortstack{2.905\\(90.6)} \\
meps21 & \shortstack{4.685\\(89.8)} & \shortstack{3.830\\(90.1)} & \shortstack{3.679\\(90.1)} & \shortstack{3.498\\(90.0)} & \shortstack{3.074\\(90.0)} & \shortstack{2.802\\(89.8)} \\
star & \shortstack{0.245\\(90.6)} & \shortstack{0.327\\(94.3)} & \shortstack{0.304\\(93.7)} & \shortstack{0.242\\(91.8)} & \shortstack{0.245\\(92.3)} & \shortstack{0.258\\(92.1)} \\
\bottomrule
\end{tabular}
\end{adjustbox}
\end{table*}

\begin{table*}[t]
\centering\footnotesize\setlength{\tabcolsep}{2.5pt}
\caption{Real-data split variability, all six archived splits on each dataset. Entries are mean $\pm$ sample SD across splits; $\Delta$ is MAD minus the indicated comparator within the same split. Coverage differences are percentage points. Length and interval score use the archived response normalization. Overlapping dataset splits do not provide six independent population samples; these SDs are descriptive, not population confidence intervals.}
\label{tab:real-uncertainty}
\begin{tabular}{lrrrrrrr}\toprule
& MAD length & \multicolumn{2}{c}{$\Delta$ length} & \multicolumn{2}{c}{$\Delta$ coverage} & \multicolumn{2}{c}{$\Delta$ interval score}\\
Dataset & & Vanilla & CQR & Vanilla & CQR & Vanilla & CQR\\\midrule
BIKE & $0.742\pm0.131$ & $-0.063\pm0.090$ & $0.056\pm0.143$ & $1.162\pm1.498$ & $0.540\pm2.057$ & $-0.224\pm0.124$ & $0.124\pm0.178$ \\
BIO & $1.479\pm0.098$ & $-0.227\pm0.072$ & $0.072\pm0.104$ & $0.202\pm0.289$ & $0.117\pm0.516$ & $-0.237\pm0.069$ & $0.234\pm0.055$ \\
BLOG & $3.080\pm0.376$ & $-0.640\pm0.376$ & $0.898\pm0.400$ & $-0.087\pm0.367$ & $0.023\pm0.553$ & $-3.613\pm1.927$ & $2.710\pm2.272$ \\
COM & $1.755\pm0.109$ & $-0.425\pm0.104$ & $0.109\pm0.122$ & $-0.222\pm1.615$ & $0.444\pm2.248$ & $-0.443\pm0.062$ & $0.074\pm0.163$ \\
FB1 & $2.176\pm0.229$ & $-0.506\pm0.274$ & $0.294\pm0.205$ & $-0.130\pm0.454$ & $-0.054\pm0.529$ & $-2.839\pm1.423$ & $2.988\pm1.517$ \\
FB2 & $2.248\pm0.434$ & $-0.271\pm0.305$ & $0.285\pm0.405$ & $0.199\pm0.198$ & $0.048\pm0.479$ & $-2.312\pm1.846$ & $3.729\pm1.999$ \\
MEPS19 & $3.693\pm0.225$ & $-1.020\pm0.269$ & $0.039\pm0.250$ & $0.373\pm0.494$ & $-0.084\pm0.679$ & $-2.457\pm0.522$ & $-0.804\pm0.541$ \\
MEPS20 & $3.653\pm0.275$ & $-0.883\pm0.451$ & $0.018\pm0.276$ & $0.222\pm0.973$ & $0.000\pm0.606$ & $-1.796\pm0.845$ & $-0.113\pm0.916$ \\
MEPS21 & $3.830\pm0.291$ & $-0.855\pm0.500$ & $0.332\pm0.438$ & $0.340\pm1.022$ & $0.170\pm0.890$ & $-2.712\pm0.634$ & $-1.066\pm0.494$ \\
STAR & $0.327\pm0.081$ & $0.081\pm0.080$ & $0.085\pm0.080$ & $3.744\pm5.020$ & $2.462\pm5.579$ & $0.055\pm0.054$ & $0.075\pm0.041$ \\
\bottomrule\end{tabular}
\end{table*}

MAD is shorter than vanilla CP on nine datasets and CQR on none, but has lower mean interval score than CQR on all three MEPS datasets. Split SDs and paired differences quantify partition sensitivity; overlapping splits are not independent population replications.
\subsection{Finite-bootstrap checks in the supplementary benchmarks}
\label{app:mc}
For each archived four-signal spline fit, partition the 100 independent bootstrap draws into disjoint blocks: four of size 25 or two of size 50. In the two previously weak neural homoscedastic uniform settings, reuse each of the 20 training samples and its independent 256-fit reference but draw 200 new bootstrap samples. The network, fixed initialization and 400 full-batch Adam updates match the earlier neural study; inference uses the same grid. Batched fitting changes computation only, and independent single-model inference checks its numerical agreement.

The block decomposition and estimators follow Eq.~\eqref{eq:bootstrap-mc}. Nested-prefix correlations measure a different, dependent comparison from disjoint-block variance components.

Across the 16 spline cells, mean single-map correlation rises from .647 to .693 to .721 at $B=25,50,100$, and normalized-shape error falls from .263 to .226 to .208. The mean cellwise MC fraction is 50.9\% at $B=25$ and 33.6\% at $B=50$. For the neural cells, larger $B$ improves alignment but does not resolve it: mean correlation at $B=200$ is .413 for $n=250$ and .640 for $n=1000$. At $B=100$, the raw-MAD MC fractions are 25.7\% and 47.6\%, respectively. The remaining discrepancy cannot be assigned uniquely to bootstrap bias, training-data variation or reference error by this experiment. Table~\ref{tab:mc} retains every setting.

\begin{table*}[t]
\centering\small\setlength{\tabcolsep}{6pt}
\caption{Finite-bootstrap diagnosis. Mean individual-map Spearman correlation against the independent reference (20 training samples per row), using nested bootstrap prefixes. MC fraction is the disjoint-block estimate of within-training Monte Carlo variance divided by total variance of the finite-$B$ raw MAD, averaged over grid points before taking the ratio. A dash means no larger prefix or no replicate blocks, not zero variance. U/C denote uniform/concentrated designs; Hom./Het. denote noise profiles. Neural rows are homoscedastic/uniform and reuse fixed training samples but use 200 new bootstrap fits per sample.}
\label{tab:mc}
\begin{tabular}{lrrrrrrr}\toprule
&\multicolumn{4}{c}{Mean correlation}&\multicolumn{3}{c}{MC fraction (\%)}\\
Setting&$B=25$&50&100&200&$B=25$&50&100\\\midrule
Neural, $n=1000$ & 0.468 & 0.536 & 0.585 & 0.640 & 79.5 & 62.5 & 47.6 \\
Neural, $n=250$ & 0.305 & 0.342 & 0.378 & 0.413 & 60.3 & 42.8 & 25.7 \\
Cubic, Het./C & 0.788 & 0.817 & 0.818 & -- & 31.4 & 20.6 & -- \\
Cubic, Het./U & 0.690 & 0.740 & 0.794 & -- & 59.3 & 42.5 & -- \\
Cubic, Hom./C & 0.694 & 0.716 & 0.736 & -- & 37.6 & 22.4 & -- \\
Cubic, Hom./U & 0.306 & 0.396 & 0.428 & -- & 69.8 & 53.4 & -- \\
Exponential, Het./C & 0.812 & 0.832 & 0.842 & -- & 38.5 & 20.3 & -- \\
Exponential, Het./U & 0.716 & 0.766 & 0.798 & -- & 53.0 & 37.1 & -- \\
Exponential, Hom./C & 0.755 & 0.782 & 0.793 & -- & 39.4 & 28.7 & -- \\
Exponential, Hom./U & 0.358 & 0.434 & 0.477 & -- & 63.3 & 40.5 & -- \\
Sine, Het./C & 0.780 & 0.797 & 0.812 & -- & 36.5 & 17.0 & -- \\
Sine, Het./U & 0.713 & 0.793 & 0.821 & -- & 61.7 & 43.4 & -- \\
Sine, Hom./C & 0.742 & 0.785 & 0.813 & -- & 45.1 & 25.2 & -- \\
Sine, Hom./U & 0.389 & 0.487 & 0.529 & -- & 66.6 & 42.3 & -- \\
Spiky, Het./C & 0.803 & 0.809 & 0.826 & -- & 40.8 & 25.9 & -- \\
Spiky, Het./U & 0.709 & 0.746 & 0.785 & -- & 62.5 & 40.5 & -- \\
Spiky, Hom./C & 0.640 & 0.676 & 0.689 & -- & 37.8 & 24.2 & -- \\
Spiky, Hom./U & 0.462 & 0.520 & 0.582 & -- & 70.1 & 53.9 & -- \\
\bottomrule\end{tabular}
\end{table*}

\FloatBarrier

\end{document}